\documentclass[letterpaper]{article} 
\usepackage{aaai2027} 
\usepackage[hyphens]{url}  
\usepackage{graphicx} 
\usepackage{natbib}  
\usepackage{caption} 
\usepackage{algorithm}
\usepackage{algorithmic}
\usepackage{amssymb}
\usepackage{amsmath}
\usepackage{subcaption}
\usepackage{multirow}
\usepackage{newfloat}
\usepackage{listings}
\DeclareCaptionStyle{ruled}{labelfont=normalfont,labelsep=colon,strut=off} 
\floatstyle{ruled}
\newfloat{listing}{tb}{lst}{}
\floatname{listing}{Listing}

\usepackage{booktabs}

\usepackage{aaai2027}  
\usepackage[hyphens]{url}  
\usepackage{graphicx} 
\usepackage{natbib}  
\usepackage{caption} 
\usepackage{algorithm}
\usepackage{algorithmic}
\usepackage{amsmath}
\usepackage{amssymb}
\usepackage{multirow}
\usepackage{newfloat}
\usepackage{listings}
\DeclareCaptionStyle{ruled}{labelfont=normalfont,labelsep=colon,strut=off} 
\floatstyle{ruled}
\newfloat{listing}{tb}{lst}{}
\floatname{listing}{Listing}

\usepackage{booktabs}

\title{Trust-Region Guided Selective Representation Transfer for Prompt-Based Continual Learning}
\author {
    Yiwen Wang\textsuperscript{\rm 1},
    Weihao Tang\textsuperscript{\rm 2},
    Diana Benavides-Prado\textsuperscript{\rm 3},
    Yun Sing Koh\textsuperscript{\rm 1}
}
\affiliations {
    \textsuperscript{\rm 1}School of Computer Science, University of Auckland\\
    \textsuperscript{\rm 2}Department of Electrical, Computer and Software Engineering, University of Auckland\\
    \textsuperscript{\rm 3}School of Electronic Engineering and Computer Science, Queen Mary University of London\\
    yiwen.wang@auckland.ac.nz, weihao.tang@auckland.ac.nz, d.benavidesprado@qmul.ac.uk,
    y.koh@auckland.ac.nz
}

\begin{document}

\maketitle

\begin{abstract}
Prompt-based continual learning (CL) has shown strong potential for adapting large pre-trained models to sequential tasks while mitigating catastrophic forgetting in a parameter-efficient manner.
Existing methods typically rely on prompt isolation or heuristic prompt reuse to reduce task interference.
However, such strategies rarely model task transferability in the representation space, which may suppress positive transfer across related tasks or introduce negative transfer from unrelated ones. This makes historical knowledge reuse unreliable and suboptimal. To address this issue, we propose the \textbf{Tr}ust-Region G\textbf{u}ided \textbf{S}elective Representation \textbf{T}ransfer (\textbf{TRUST}) framework for prompt-based CL. The key idea is to replace heuristic prompt reuse with transferability-aware source selection in the representation space. TRUST estimates task transferability from prompt-induced representation shifts, constructs layer-wise trust regions to identify reliable historical sources, and fuses their knowledge directly at the representation level. The fused representation is further distilled into the current prompt, enabling selective knowledge transfer without modifying previously learned prompts. Extensive experiments demonstrate that TRUST achieves state-of-the-art performance over existing prompt-based CL methods across diverse benchmarks and task granularities.
\end{abstract}

\section{Introduction}
Continual learning (CL) aims to learn a sequence of tasks while preserving previously acquired knowledge \cite{cl,clsurvey}. Despite the strong generalization ability of large pre-trained models, adapting them to sequential tasks remains challenging due to catastrophic forgetting (CF), where learning new tasks may degrade performance on old ones \cite{Revisiting,clsurveywithpretrained,qtuning}. Prompt-based continual learning has recently emerged as a promising solution by freezing the pre-trained backbone and learning lightweight task-specific prompts \cite{MultiGPrompt,convprompt,wang_self}. By restricting task adaptation to a small set of prompt parameters, these methods can reduce interference in the backbone and achieve parameter-efficient continual adaptation \cite{qiaoprompt,elogicprompt}. 

\begin{figure*}[t]
\centering
\includegraphics[width=0.95\textwidth]{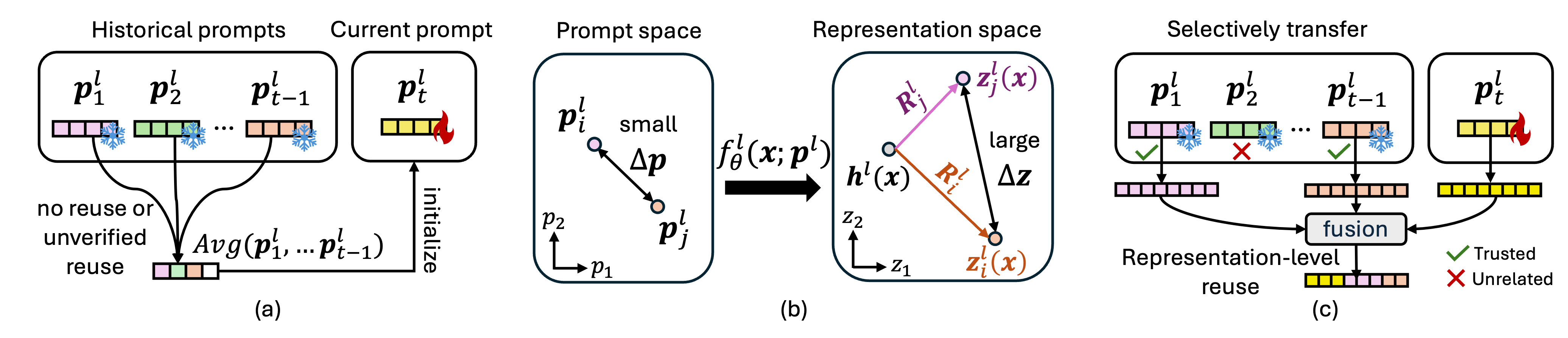} 
\caption{
Motivation of this work. 
(a) Prompt isolation prevents knowledge transfer, while unverified reuse may cause negative transfer from unrelated tasks. 
(b) Prompt-space similarity is an unreliable proxy for task relatedness because prompts induce nonlinear, layer-dependent representation shifts through the frozen backbone. 
(c) TRUST enables selective transfer by identifying reliable historical sources in the representation space and fusing only transferable representations for current-task learning.
}
\label{fig1}
\end{figure*}

However, most existing prompt-based CL methods either isolate prompts across tasks or reuse historical prompts in a heuristic manner, without explicitly modeling task transferability in the representation space~\cite{sprompt,dualprompt,hide}.
This leads to several key limitations that hinder reliable knowledge reuse, as illustrated in Fig.~\ref{fig1}. First, strict task-wise prompt isolation prevents knowledge sharing across related tasks, thereby suppressing positive transfer and limiting the model's ability to exploit shared task structures~\cite{l2p,convprompt,moe_adapter}. 
Second, heuristic prompt reuse strategies, such as initializing a new prompt from averaged historical prompts, do not evaluate whether the reused prompts are transferable to the current task. 
Consequently, they may introduce irrelevant information from unrelated tasks and cause negative transfer~\cite{coda,vq}. 
Third, most existing methods reuse knowledge directly at the prompt level, although prompts affect predictions through highly non-linear and layer-dependent representations in the frozen backbone~\cite{ovor,rainbow,smope}. Therefore, prompt-level manipulation may not faithfully capture task relatedness in the representation space, making knowledge transfer indirect and suboptimal. 
These limitations raise a key research question: 
\textit{How can we explicitly model task transferability in the representation space and selectively reuse only reliable historical knowledge to promote positive transfer?}

To address this question, we propose \textbf{TRUST}, a \textbf{Tr}ust-\textbf{R}egion G\textbf{u}ided \textbf{S}elective Representation \textbf{T}ransfer framework for prompt-based CL. 
As illustrated in Fig.~\ref{fig1}(c), the key idea of TRUST is to estimate task transferability in the representation space, identify reliable historical sources, and transfer only selected knowledge to the current task. 
Accordingly, TRUST consists of two key components: \textit{transferability-aware trust region selection} and \textit{trust-region guided representation fusion}. 
The first component identifies reliable historical sources by characterizing each task with the representation shift induced by its prompt, rather than with the prompt parameters themselves. 
These prompt-induced representation shifts are compared at each layer to estimate task transferability, forming a layer-wise trust region that retains only transferable historical sources. 
The second component transfers knowledge from the selected sources directly in the representation space through a student-teacher fusion structure. 
Specifically, the student branch learns the current task prompt, while the teacher branch acts as an adaptive representation aggregator that retrieves task-relevant information from trusted historical sources, adapts it to the current task context, and recursively fuses it into the current representation across layers. 
The resulting fused representation is then distilled into the student branch, enabling the current prompt to absorb reliable historical knowledge without modifying previously learned prompts. In this way, TRUST enables selective representation-level transfer from related tasks while reducing interference from unrelated ones. 
Our contributions are summarized as follows:
\begin{itemize}
\item We introduce TRUST, a unified framework for prompt-based continual learning that reframes prompt reuse as a selective and representation-driven process, rather than a fixed isolation or heuristic reuse strategy. This perspective provides a principled way to balance knowledge preservation and transfer across tasks.
\item We propose a transferability-aware trust region selection mechanism that characterizes tasks through their prompt-induced representation shifts and identifies reliable knowledge sources via layer-wise compatibility. This offers a new lens for understanding task transferability in prompt-based CL beyond prompt-level similarity.
\item We develop a trust-region guided representation fusion strategy that retrieves, adapts, and fuses knowledge from trusted sources, and distills transferable information into the current task prompt. This enables direct and effective knowledge sharing in the space where prompts ultimately influence model behavior.
\end{itemize}

\section{Related Work}
\paragraph{Continual learning.}
CL aims to learn a sequence of tasks while preserving previously acquired knowledge. Existing CL methods can be broadly divided into three categories: memory-based, architecture-based, and regularization-based methods. Memory-based approaches store or generate representative samples from previous tasks to rehearse old knowledge during new-task learning~\citep{icarl,der,star}. Architecture-based methods allocate task-specific parameters or dynamically expand model components to reduce task interference~\citep{packnet,arche,foster}. Regularization-based methods constrain the update of important parameters to prevent forgetting~\citep{si,oewc,wang2026detect}. Despite the progress of these CL methods, the rise of large pre-trained foundation models has shifted recent research to parameter-efficient continual adaptation.

\paragraph{Prompt-based continual learning.}
Prompt-based CL adapts pre-trained models to sequential tasks by learning lightweight prompts while keeping the backbone frozen~\cite{cl2}. Existing methods mainly focus on prompt organization and routing. L2P~\citep{l2p} selects prompts from a shared pool via query-key matching, while DualPrompt~\citep{dualprompt} decomposes prompts into task-general and task-specific components. Recent works further improve prompt utilization through evolutionary selection~\citep{evoprompt}, convolutional prompt design~\citep{convprompt}, consistency-based routing~\citep{cprompt}, and robust routing under distribution shifts~\citep{NoRGa}. Despite these advances, existing methods still lack a principled mechanism for transferability-aware knowledge reuse. Shared prompt-pool methods~\citep{vq} may overwrite previous knowledge, whereas prompt-isolation methods ~\citep{coda} preserve old prompts but restrict positive transfer. Other methods, such as HiDe-Prompt~\citep{hide}, reuse historical prompts through initialization or weighted combination without explicitly assessing their transferability. Moreover, prompt-level reuse~\citep{rainbow} is indirect because prompts influence predictions through non-linear, layer-dependent representation changes. These limitations motivate the need for a transferability-aware selective transfer framework that identifies reliable historical knowledge and reuses it directly in the representation space.

\begin{figure*}[t]
\centering
\includegraphics[width=0.95\textwidth]{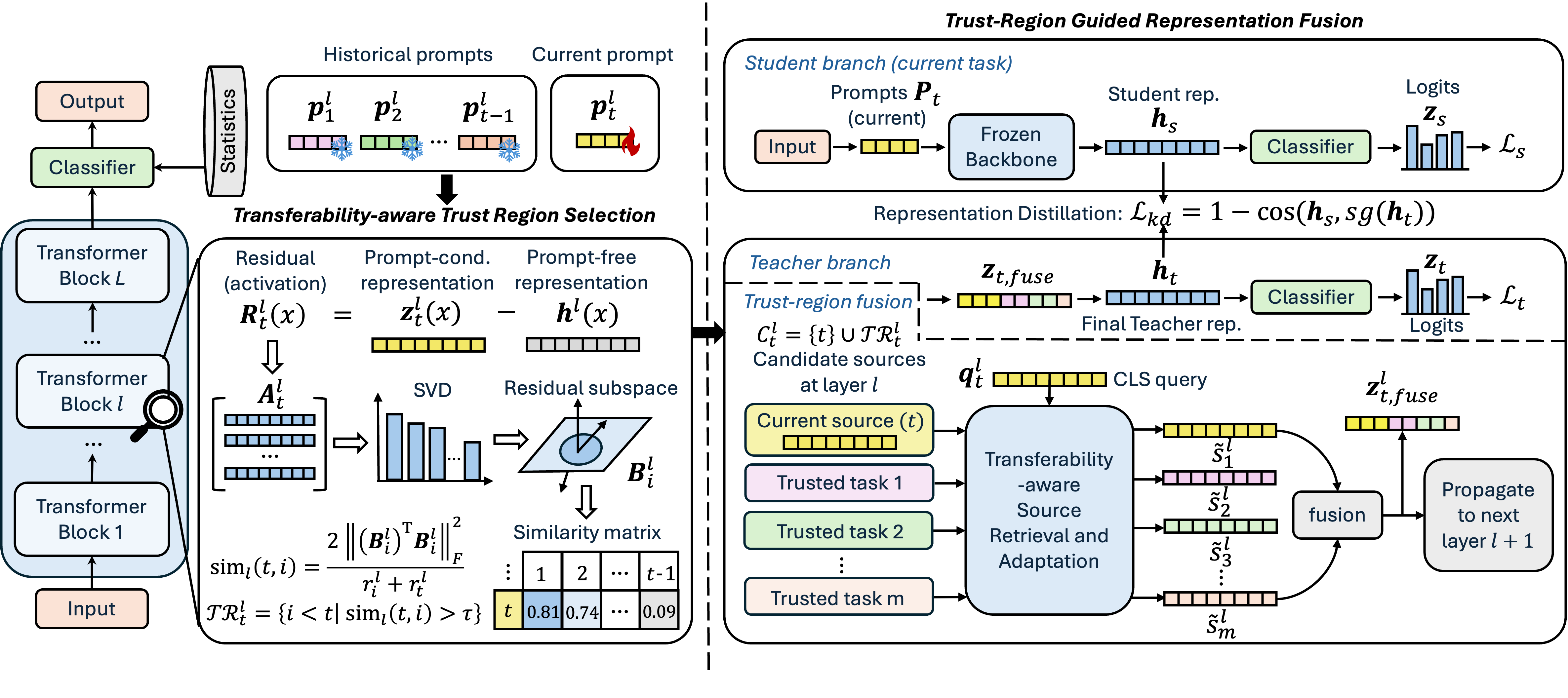} 
\caption{Overview of the proposed \textbf{TRUST} framework. TRUST characterizes each task by prompt-induced representation residuals and constructs layer-wise residual subspaces to estimate task transferability. For each fusion layer, only historical tasks whose subspaces are compatible with the current task are selected as trust-region sources. The selected historical sources are retrieved, adapted, and fused at the representation level in a teacher branch, whose fused representation is distilled into the student branch to guide current prompt learning. Class-wise statistics are further used to stabilize training.}
\label{fig2}
\end{figure*}
\section{Method}

\subsection{Problem Formulation}
We consider a class-incremental learning scenario with a sequence of tasks $\{\mathcal{D}_1,\mathcal{D}_2,\ldots,\mathcal{D}_T\}$. At task $t$, the model receives a dataset $\mathcal{D}_t=\{(\boldsymbol{x}_t^i,y_t^i)\}_{i=1}^{N_t}$, where $\boldsymbol{x}_t^i\in\mathcal{X}$ denotes the $i$-th input sample and $y_t^i\in\mathcal{Y}_t$ is its label~\cite{clsurvey2}. We build our model upon a pre-trained Vision Transformer (ViT)~\citep{vit}, denoted by $f_\theta$, which consists of $L$ Transformer blocks. The backbone parameters $\theta$ are frozen throughout the CL process. Following task-specific prompt learning, each task $\mathcal{D}_t$ is associated with a set of layer-wise prompts $\boldsymbol{P}_t=\{\boldsymbol{p}_t^l\}_{l\in L}$, where $\boldsymbol{p}_t^l\in\mathbb{R}^{L_p\times D}$ denotes the prompt inserted at layer $l$. Here, $L_p$ is the prompt length and $D$ is the embedding dimension. Once task $t$ is learned, its prompt set $\boldsymbol{P}_t$ is frozen and stored for future tasks. In this work, we adopt prefix tuning~\citep{prefix}, where each prompt is decomposed into key and value prefixes, $\boldsymbol{p}_{t,K}^l$ and $\boldsymbol{p}_{t,V}^l$, which are prepended to the key and value representations in the multi-head self-attention layer.

\paragraph{Overview.}
We propose \textbf{TRUST}, a \textbf{Tr}ust-\textbf{R}egion G\textbf{u}ided \textbf{S}elective Representation \textbf{T}ransfer framework for prompt-based CL. 
As illustrated in Fig.~\ref{fig2}, TRUST contains two main components: transferability-aware trust region selection and trust-region guided representation fusion. 
After each task is learned, TRUST constructs and stores its layer-wise prompt residual subspaces, which summarize the dominant representation shifts induced by the learned task prompt. 
When a new task arrives, TRUST constructs the current task subspaces and compares them with the stored historical subspaces to measure representation-space compatibility as a proxy for task transferability. 
Based on this measure, TRUST selects a layer-wise trust region of reliable historical sources. 
The selected sources are then used for representation-level fusion: a teacher branch retrieves, adapts, and fuses representations from trusted historical tasks. The fused teacher representation is distilled into the student branch for current prompt learning, allowing the current prompt to absorb transferable historical knowledge. In this way, TRUST avoids both prompt isolation and indiscriminate prompt reuse, enabling reliable knowledge transfer while mitigating interference from unrelated tasks.

\subsection{Transferability-aware Trust Region Selection}
In CL, previous tasks may have different degrees of relevance to the current task. Reusing knowledge from related tasks can facilitate positive transfer, whereas incorporating unrelated tasks may introduce interference. Therefore, the key to reliable historical knowledge reuse is to estimate task transferability and select only trustworthy sources \cite{trgp}. To this end, we define a layer-wise prompt-induced residual subspace for each task. This subspace characterizes how a task-specific prompt changes the frozen backbone representation, and provides a geometric basis for measuring task compatibility. Since different Transformer layers encode information at different semantic granularities, we perform trust region selection separately for each layer.
\paragraph{Prompt Residual Subspace Construction.}
Instead of comparing raw hidden features or prompt parameters directly, we explicitly model the representation shift induced by a task-specific prompt. For task $t$, layer $l$, and input sample $\boldsymbol{x}$, we define the prompt residual representation as
\begin{equation} 
\boldsymbol{R}_{t}^{l}(\boldsymbol{x}) = \boldsymbol{z}_{t}^{l}(\boldsymbol{x}) - \boldsymbol{h}^{l}(\boldsymbol{x}), 
\end{equation}
where $\boldsymbol{z}_{t}^{l}(\boldsymbol{x}) = f_{\theta}^{l}(\boldsymbol{x}; \boldsymbol{p}_{t}^{l})$ denotes the activation at layer $l$ with the task-specific prompt $\boldsymbol{p}_{t}^{l}$, and $\boldsymbol{h}^{l}(\boldsymbol{x}) = f_{\theta}^{l}(\boldsymbol{x}; \emptyset)$ denotes the corresponding activation of the frozen backbone without prompt injection. The residual $\boldsymbol{R}_{t}^{l}(\boldsymbol{x})$ isolates the task-specific effect of the prompt, making it a direct representation-space descriptor for estimating task transferability \cite{residual}. After learning task $t$, we collect residual representations from $n$ samples and form the residual activation matrix
\begin{equation} 
\boldsymbol{A}_{t}^{l} = [ \boldsymbol{R}_{t}^{l}(\boldsymbol{x}_{t}^1), \boldsymbol{R}_{t}^{l}(\boldsymbol{x}_{t}^2), \ldots, \boldsymbol{R}_{t}^{l}(\boldsymbol{x}_{t}^n) ] \in \mathbb{R}^{d_l \times n}, \end{equation} 
where $d_l$ is the representation dimension at layer $l$. We apply Singular Value Decomposition (SVD) to $\boldsymbol{A}_{t}^{l}$:
\begin{equation} \boldsymbol{A}_{t}^{l} = \boldsymbol{U}_{t}^{l} \boldsymbol{\Sigma}_{t}^{l} (\boldsymbol{V}_{t}^{l})^{\top}, 
\end{equation}
where $\boldsymbol{U}_{t}^{l}=[\boldsymbol{u}_{t,1}^{l},\ldots,\boldsymbol{u}_{t,d_l}^{l}] \in \mathbb{R}^{d_l \times d_l}$ contains the left singular vectors, $\boldsymbol{V}_{t}^{l}=[\boldsymbol{v}_{t,1}^{l},\ldots,\boldsymbol{v}_{t,n}^{l}] \in \mathbb{R}^{n \times n}$ contains the right singular vectors, and $\boldsymbol{\Sigma}_{t}^{l}$ contains singular values $\{\sigma_{t,k}^{l}\}_{k=1}^{\min(d_l,n)}$ in descending order. To obtain a compact subspace basis, we select the smallest rank $r_t^l$ whose cumulative energy exceeds a threshold $\eta$:
\begin{equation} r_t^l = \min \left\{ r: \frac{ \sum_{k=1}^{r}(\sigma_{t,k}^{l})^2 }{ \sum_{k=1}^{\min(d_l,n)}(\sigma_{t,k}^{l})^2 } \geq \eta \right\}. \end{equation}
Equivalently, the rank-$r_t^l$ approximation of $\boldsymbol{A}_{t}^{l}$ is given by 
\begin{equation} 
(\boldsymbol{A}_{t}^{l})_{r_t^l} = \sum_{k=1}^{r_t^l} \sigma_{t,k}^{l} \boldsymbol{u}_{t,k}^{l} (\boldsymbol{v}_{t,k}^{l})^{\top}. 
\end{equation} 
The basis of the prompt residual subspace is then defined as \begin{equation} \boldsymbol{B}_{t}^{l} = [ \boldsymbol{u}_{t,1}^{l}, \boldsymbol{u}_{t,2}^{l}, \ldots, \boldsymbol{u}_{t,r_t^l}^{l} ], \quad \mathcal{S}_{t}^{l} = \mathrm{span}(\boldsymbol{B}_{t}^{l}). \end{equation} 

Thus, each task is represented by a compact layer-wise subspace capturing the dominant directions of its prompt-induced representation shift. After learning task $t$, we store $\mathcal{S}_{t}^{l}$ as historical subspaces, which are later compared with the current-task subspaces to estimate representation-level transferability and identify potentially beneficial source tasks.
\paragraph{Layer-wise Trust Region Selection.} When learning a new task $t$, we construct its prompt residual subspace $\mathcal{S}_{t}^{l}$ at each layer using the same procedure. We then estimate the transferability between task $t$ and each previous task $i < t$ by measuring representation-space compatibility: 
\begin{equation} 
\mathrm{sim}_l(t,i) = \frac{2\left\|(\boldsymbol{B}_{i}^{l})^\top \boldsymbol{B}_{t}^{l}\right\|_F^2} {r_i^l + r_t^l}. \end{equation} 

This score aggregates the squared cosines of principal angles between two subspaces and normalizes them by their effective dimensions. 
It can be interpreted as one minus the rank-normalized projection-matrix distance between the two subspaces, with the derivation provided in the appendix. A larger value indicates stronger representation-space compatibility, suggesting that task $i$ is more likely to provide transferable knowledge for task $t$ at layer $l$. Based on this, we define the layer-wise trust region as the set of historical tasks whose subspaces are sufficiently compatible with the current task:
\begin{equation} 
\mathcal{TR}_t^l = \{ i < t \mid \mathrm{sim}_l(t,i) > \tau \}
\end{equation} 
where $\tau$ is a transferability tolerance. This layer-wise selection allows TRUST to identify reliable historical sources at different semantic levels, enabling transferable knowledge to be selectively reused while excluding unrelated tasks to mitigate negative transfer.

\begin{table*}[t]
\centering
\begin{tabular}{llcccccc}
\toprule
\multirow{2}{*}{\textbf{Method}} & \multirow{2}{*}{\textbf{Pub.}}&
\multicolumn{2}{c}{\textbf{CIFAR-100}} &
\multicolumn{2}{c}{\textbf{CUB-200}} &
\multicolumn{2}{c}{\textbf{ImageNet-R}} \\
\cmidrule(lr){3-4} \cmidrule(lr){5-6} \cmidrule(lr){7-8}
& & FAA($\uparrow$) & CAA($\uparrow$) & FAA($\uparrow$) & CAA($\uparrow$) & FAA($\uparrow$) & CAA($\uparrow$) \\
\midrule
Joint-Train. & & 93.28$\pm$0.16 & -- & 89.61$\pm$0.15 & -- & 80.36$\pm$0.87 & -- \\
FT++ & & 54.46$\pm$0.99 & 72.56$\pm$0.68 & 24.36$\pm$2.09 & 48.69$\pm$1.21 & 49.99$\pm$0.89 & 60.59$\pm$1.30 \\
L2P &CVPR22 & 83.62$\pm$0.23 & 88.79$\pm$0.58 & 77.18$\pm$0.71 & 84.31$\pm$0.17 & 67.69$\pm$0.06 & 76.97$\pm$0.95 \\
DualPrompt &ECCV22 & 84.96$\pm$0.23 & 89.33$\pm$0.71 & 77.27$\pm$0.31 & 84.82$\pm$0.15 & 69.59$\pm$0.01 & 77.07$\pm$1.31 \\
S-Prompt &NeurIPS22 & 87.57$\pm$0.18 & 91.27$\pm$0.39 & 81.08$\pm$0.95 & 84.50$\pm$1.47 & 64.08$\pm$0.23 & 68.25$\pm$1.25 \\
CODA-Prompt &CVPR23 & 86.90$\pm$0.42 & 91.06$\pm$0.31 & 76.65$\pm$0.70 & 84.16$\pm$0.23 & 73.35$\pm$0.14 & 75.48$\pm$1.45 \\
HiDe-Prompt &NeurIPS23 & 88.27$\pm$0.59 & 91.38$\pm$0.78 & 85.29$\pm$0.43 & 87.13$\pm$0.30 & 73.71$\pm$0.37 & 79.14$\pm$0.72 \\
NoRGa &NeurIPS24 & 88.79$\pm$0.13 & 92.06$\pm$0.51 & 85.78$\pm$0.24 & 90.63$\pm$0.58 & 73.89$\pm$0.33 & 79.22$\pm$0.84 \\
OVOR &ICLR24 & 86.91$\pm$0.35 & 91.02$\pm$1.00 & 77.45$\pm$0.69 & 85.81$\pm$1.56 & 72.45$\pm$0.42 & 77.60$\pm$1.15 \\
EvoPrompt &AAAI24 & 87.97$\pm$0.30 & 92.26$\pm$0.86 & 80.80$\pm$0.47 & 85.84$\pm$0.38 & 74.41$\pm$0.21 & 79.09$\pm$0.80 \\
VQ-Prompt &NeurIPS24 & 88.15$\pm$0.19 & 92.10$\pm$0.43 & 85.27$\pm$0.69 & 89.21$\pm$0.68 & 74.83$\pm$0.24 & 78.91$\pm$0.62 \\
CPrompt &CVPR24 & 87.82$\pm$0.21 & 92.53$\pm$0.23 & 80.35$\pm$0.44 & 85.66$\pm$0.59 & 74.79$\pm$0.28 & 81.46$\pm$0.93 \\
RainbowPrompt &ICCV25 & 89.18$\pm$0.12 & 92.65$\pm$0.10 & 83.89$\pm$0.33 & 86.92$\pm$0.41 & 76.08$\pm$0.37 & 80.87$\pm$0.36 \\
SMoPE &ICLR26 & 89.21$\pm$0.14 & 93.57$\pm$0.73 & 86.88$\pm$0.22 & 90.49$\pm$0.63 & 74.90$\pm$0.57 & 79.96$\pm$0.81 \\
Ours &-- & \textbf{90.41$\pm$0.34} & \textbf{94.18$\pm$0.58} & \textbf{87.43$\pm$0.36} & \textbf{90.71$\pm$0.48} & \textbf{77.21$\pm$0.22} & \textbf{81.84$\pm$0.26} \\
\bottomrule
\end{tabular}
\caption{Results (\%) on CIFAR-100/CUB-200 with 10-task splits and ImageNet-R with the 20-task split.
$\uparrow$ indicates higher is better. FAA and CAA are averaged over five runs. Bold denotes the best results excluding joint training.}
\label{tab:main_results}
\end{table*}
\subsection{Trust-Region Guided Representation Fusion}
After obtaining the layer-wise trust region, we perform representation-level fusion to transfer reliable historical knowledge to the current task. Instead of fusing representations from all previous tasks, TRUST uses the current task representation as a query and retrieves information only from the selected trust-region sources. This design enables selective transfer while reducing interference from unrelated tasks.

For the current task $t$ at layer $l$, we denote the prompt-conditioned token representations as:
\begin{equation}
    \boldsymbol{Z}_{t}^{l}
    =    [\boldsymbol{z}_{t,\mathrm{cls}}^{l}, 
    \boldsymbol{z}_{t,1}^{l}, \ldots, \boldsymbol{z}_{t,m}^{l}],
\end{equation}
where $\boldsymbol{z}_{t,\mathrm{cls}}^{l}$ is the CLS token representation and $\{\boldsymbol{z}_{t,j}^{l}\}_{j=1}^{m}$ are patch token representations. We use the CLS token as the query $\boldsymbol{q}_{t}^{l} = \boldsymbol{z}_{t,\mathrm{cls}}^{l}$. For each selected historical task $i \in \mathcal{TR}_{t}^{l}$, we forward the same input through the frozen backbone with prompt $\boldsymbol{p}_{i}^{l}$ and obtain its token representations:
\begin{equation}
    \boldsymbol{Z}_{i}^{l}
    =
    [\boldsymbol{z}_{i,1}^{l}, \ldots, \boldsymbol{z}_{i,m}^{l}].
\end{equation}

We also include the current task prompt as a self-source, yielding the candidate source set $\mathcal{C}_{t}^{l} = \{t\} \cup \mathcal{TR}_{t}^{l}$.

\paragraph{Transferability-aware Source Retrieval and Adaptation.}
For each candidate source $i \in \mathcal{C}_{t}^{l}$, we retrieve source-specific information by applying cross-attention from the current CLS query to the source token representations:
\begin{equation}
    \boldsymbol{s}_{i}^{l}
    =
    \mathrm{CrossAttn}
    \left(
    \boldsymbol{q}_{t}^{l},
    \boldsymbol{Z}_{i}^{l},
    \boldsymbol{Z}_{i}^{l}
    \right),
\end{equation}
where $\mathrm{CrossAttn}(\cdot)$ denotes the cross-attention module. This operation extracts the information from source $i$ that is most relevant to the current task representation. Since the candidate sources are restricted by the trust region, the retrieved representations are expected to contain transferable information and less interference from unrelated tasks. 

Although the trust-region selection filters out low transferability sources, representations induced by different prompts may still reside in slightly different semantic spaces. Therefore, before fusion, we adapt each retrieved source representation to the current task context:
\begin{equation}
\tilde{\boldsymbol{s}}_{i}^{l}
=
\mathrm{LN}
\left(
\boldsymbol{s}_{i}^{l}
+
\mathrm{MLP}_{l}
\left(
[
\boldsymbol{s}_{i}^{l};
\boldsymbol{q}_{t}^{l}
]
\right)
\right),
\end{equation}
where $[\cdot;\cdot]$ denotes feature concatenation. The lightweight transformation network $\mathrm{MLP}_{l}(\cdot)$ uses the current query as guidance to map source representations into a task-compatible space, while the residual connection and layer normalization $LN(\cdot)$ stabilize the adaptation. This step suppresses task-irrelevant components and improves the compatibility of different source representations before fusion.

The adapted source representations are aggregated to form the fused CLS token:
\begin{equation}
\boldsymbol{z}_{t,\mathrm{fuse}}^{l}
    =
    \frac{1}{|\mathcal{C}_{t}^{l}|}
    \sum_{i \in \mathcal{C}_{t}^{l}}
    \tilde{\boldsymbol{s}}_{i}^{l}.
\end{equation}

The fused CLS token then replaces the original current task CLS token:
\begin{equation}
    \boldsymbol{Z}_{t}^{l}
    \leftarrow    [\boldsymbol{z}_{t,\mathrm{fuse}}^{l},
    \boldsymbol{z}_{t,1}^{l}, \ldots, \boldsymbol{z}_{t,m}^{l}].
\end{equation}

The updated token sequence is propagated to the next Transformer layer, making the fusion process recursive across layers. In this way, TRUST progressively integrates reliable historical knowledge into the current task representation. Overall, the proposed fusion mechanism enables selective representation transfer: only compatible historical tasks serve as sources, and knowledge is transferred directly in the representation space where prompts ultimately affect classification, without modifying previously learned prompts.
\begin{figure*}[t]
\centering
\begin{minipage}[t]{0.32\textwidth}
    \centering
    \includegraphics[width=\linewidth]{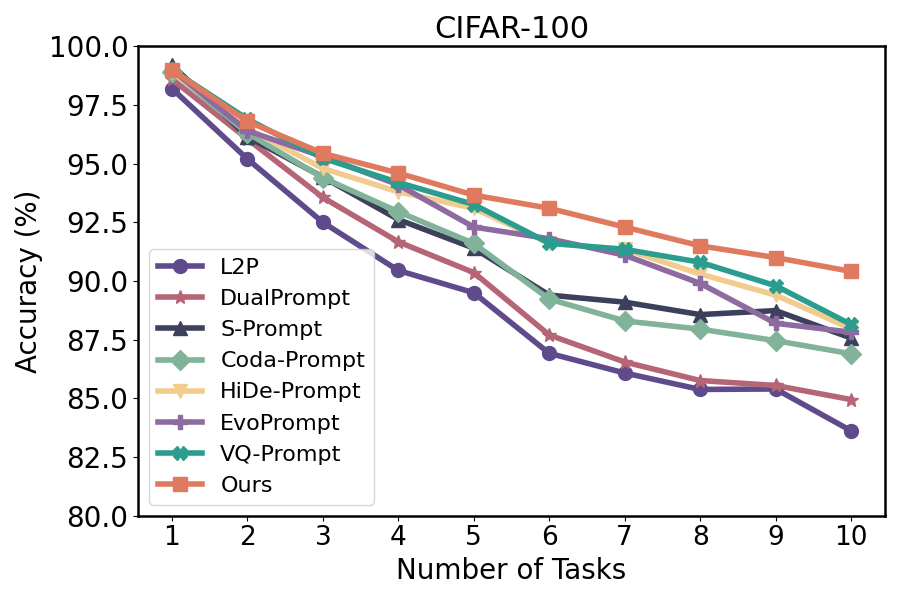}
\end{minipage}
\hfill
\begin{minipage}[t]{0.32\textwidth}
    \centering
    \includegraphics[width=\linewidth]{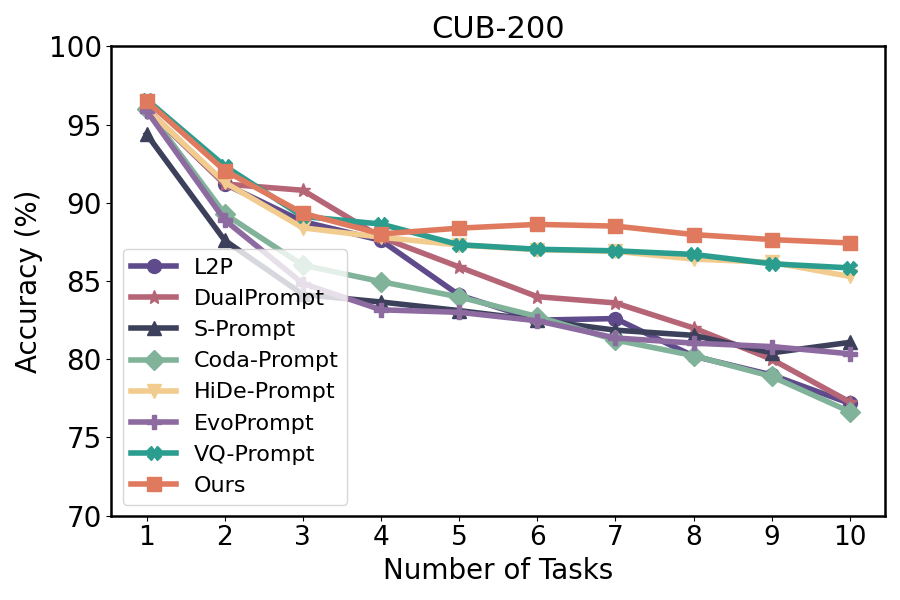}
\end{minipage}
\hfill
\begin{minipage}[t]{0.32\textwidth}
    \centering
    \includegraphics[width=\linewidth]{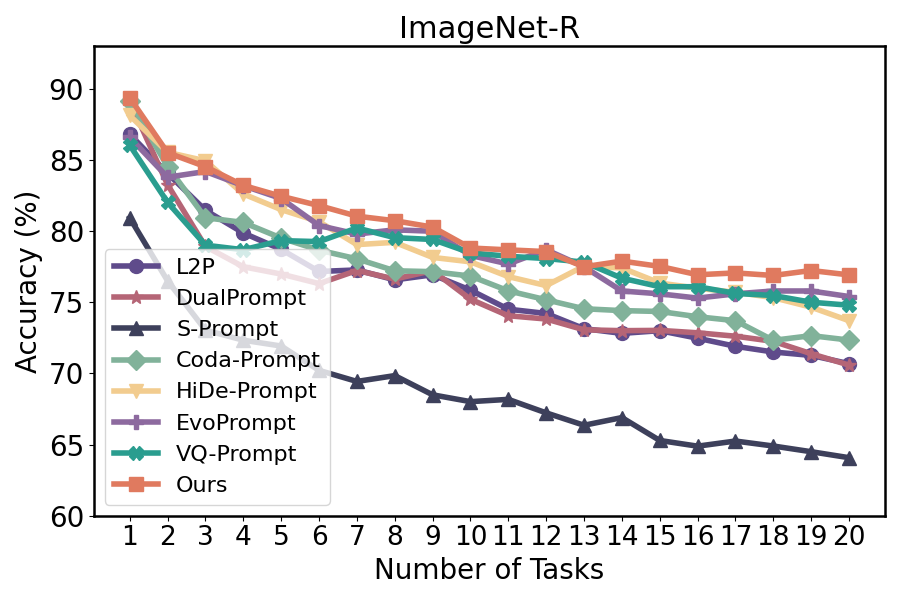}
\end{minipage}

\caption{Incremental performance of different methods on class-incremental learning benchmarks.}
\label{fig3}
\end{figure*}

\subsection{Optimization Objective}
After obtaining the trust-region-fused representation, we use it as a teacher signal to guide the learning of the current task prompt. The teacher branch integrates selected historical knowledge through representation fusion, while the student branch follows the standard prompt-conditioned path for current-task learning. Therefore, we optimize TRUST with a student-teacher objective, enabling the current prompt to absorb transferable knowledge from the fused teacher representation without modifying historical prompts.

Specifically, the student branch predicts logits $\boldsymbol{z}_{s}$ using the current task prompt and is optimized with the standard cross-entropy loss $\mathcal{L}_{\mathrm{s}}=\mathrm{CE}(\boldsymbol{z}_{s},y)$. Meanwhile, the teacher branch produces logits $\boldsymbol{z}_{t}$ from the trust-region-fused representation, and we apply an additional supervised loss $\mathcal{L}_{\mathrm{t}}=\mathrm{CE}(\boldsymbol{z}_{t},y)$ to ensure that the fused teacher representation remains discriminative for the current task. Let $\boldsymbol{h}_{s}$ and $\boldsymbol{h}_{t}$ denote the pre-logits representations before the classifier in the student and teacher branches, respectively. To transfer the fused knowledge back to the current prompt, we impose a representation-level distillation loss:
\begin{equation}
    \mathcal{L}_{\mathrm{kd}}
    =
    1-\cos(\boldsymbol{h}_{s}, \mathrm{sg}(\boldsymbol{h}_{t})),
\end{equation}
where $\mathrm{sg}(\cdot)$ denotes stop-gradient. This loss aligns the student representation with the fused teacher representation while keeping the teacher target fixed. In addition, we adopt a lightweight prompt-key routing regularizer to stabilize prompt selection. Let $\boldsymbol{q}(\boldsymbol{x})$ denote the input query feature, $\boldsymbol{K}$ denote the set of prompt keys, and $\gamma$ be a temperature parameter. The routing loss is defined as 
$
\mathcal{L}_{\mathrm{router}}
    =
    \mathrm{CE}
    \left(
    \mathrm{softmax}
    \left(
    {\boldsymbol{q}(\boldsymbol{x})^\top \boldsymbol{K}}/{\gamma}
    \right),
    t
    \right)$, where $t$ is the current task index. This term encourages the input query to match the current task key relative to other prompt keys. The total objective is formulated as
\begin{equation}
    \mathcal{L}
    =
    \ \mathcal{L}_{\mathrm{s}}
    +
    \lambda_{\mathrm{t}}
    \mathcal{L}_{\mathrm{t}}
    +
    \lambda_{\mathrm{kd}}
    \mathcal{L}_{\mathrm{kd}}   +\lambda_{\mathrm{router}}\mathcal{L}_{\mathrm{router}},
\end{equation}
where $\lambda_{\mathrm{t}}$, $\lambda_{\mathrm{kd}}$, and $\lambda_{\mathrm{router}}$ are balancing coefficients. Through this objective, the student branch learns the current task under direct supervision, while the trust-region teacher provides a stable fused representation target for transferring selected historical knowledge. In addition, we employ a lightweight classifier stabilization strategy similar to \citet{hide}. After each task, class-wise representation statistics are estimated from the learned prompts and used to generate pseudo-representations for classifier regularization. This auxiliary procedure stabilizes classifier training and prevents bias amplification during prompt learning, while remaining orthogonal to the proposed trust-region guided representation fusion mechanism.
\section{Experiments}
\subsection{Experimental Details}
\paragraph{Datasets.} We evaluate TRUST on three representative CL benchmarks: CIFAR-100 \cite{cifar100}, CUB-200 \cite{CUB_200_2011}, and ImageNet-R \cite{imagenetr}. CIFAR-100 contains 100 classes, which we randomly partition into 10 tasks. CUB-200 comprises fine-grained images of 200 bird species, randomly divided into 10 tasks with 20 classes each. ImageNet-R contains 200 ImageNet classes with diverse renditions and distribution shifts, making it a challenging benchmark for robustness and continual adaptation, and is split into 5, 10, or 20 disjoint tasks.
\paragraph{Baselines.} We compare TRUST against representative prompt-based CL methods: L2P \cite{l2p}, DualPrompt \cite{dualprompt}, S-Prompt \cite{sprompt}, CODA-Prompt \cite{coda}, HiDe-Prompt \cite{hide}, NoRGa \cite{NoRGa}, OVOR \cite{ovor}, EvoPrompt \cite{evoprompt}, VQ-Prompt \cite{vq}, CPrompt \cite{cprompt}, RainbowPrompt \cite{rainbow}, and SMoPE \cite{smope}. We include “Joint Training” as the upper-bound. To establish a lower bound, we employ “FT++” as the sequential learning baseline.
\paragraph{Evaluation Metrics.}
 We adopt two widely used CL metrics, Final Average Accuracy (FAA) and
Cumulative Average Accuracy (CAA), as they inherently capture both plasticity and forgetting. FAA measures the overall average accuracy across all $T$ tasks after training. CAA measures the overall performance after learning each incremental task. 

\paragraph{Implementation Details.}
We follow the training protocol of \citet{vq}, including the optimizer, learning rate of $0.03$, and a batch size of $64$. We train CIFAR-100 for
20 epochs, CUB-200 and ImageNet-R for 50 epochs.
Each task uses a single base prompt with prompt length $L_p=20$, and representation fusion is applied to five selected MSA layers. 
By default, we use a pretrained ViT-B/16 backbone. More details are provided in the appendix.
\subsection{Experimental Results}
\paragraph{Overall Performance.}
Table~\ref{tab:main_results} summarizes the main results on CIFAR-100, CUB-200, and ImageNet-R (20-task splits) under the class-incremental setting. Across all benchmarks, TRUST achieves the best performance on both FAA and CAA among all prompt-based CL methods, demonstrating its effectiveness in maintaining final performance while enabling reliable knowledge transfer over long task sequences. On CIFAR-100, TRUST obtains 90.41\% FAA and 94.18\% CAA, outperforming the strongest prior method, SMoPE, by +1.20\% FAA and +0.61\% CAA. On the fine-grained CUB-200 benchmark, TRUST achieves 87.43\% FAA and 90.71\% CAA, improving over the FAA result from NoRGa by +1.65\%. Compared with RainbowPrompt, TRUST brings larger gains of +3.54\% FAA and +3.79\% CAA, suggesting that trust-region-based source selection is particularly beneficial when fine-grained class similarities make task interference more severe. On ImageNet-R, which contains stronger distribution shifts, TRUST reaches 77.21\% FAA and 81.84\% CAA, improving over SMoPE by +2.31\% FAA and +1.88\% CAA. These results show that TRUST consistently improves performance by selecting reliable historical sources and transferring knowledge directly in the representation space. Results under different task granularities on ImageNet-R are reported in the appendix.
\begin{table}[t]
\centering
\begin{tabular}{p{0.27\columnwidth} p{0.12\columnwidth} p{0.12\columnwidth} p{0.12\columnwidth} p{0.12\columnwidth}}
  \toprule
  \multirow{2}{*}{\textbf{Method}} &
  \multicolumn{2}{c}{\textbf{iBOT-1K}} &
  \multicolumn{2}{c}{\textbf{DINO-1K}} \\
  \cmidrule(lr){2-3} \cmidrule(lr){4-5}
  & FAA($\uparrow$) & CAA($\uparrow$) & FAA($\uparrow$) & CAA($\uparrow$) \\
  \midrule
  DualPrompt & 61.51 & 67.11 & 58.57 & 64.89 \\
  CODA-Prompt & 66.56 & 73.14 & 63.15 & 69.73 \\
  OVOR & 69.46 & 74.95 & 66.55 & 72.89 \\
  HiDe-Prompt & 65.34 & 71.67 & 62.94 & 70.04 \\
  NoRGA & 65.81 & 72.11 & 63.02 & 70.25 \\
  Ours & \textbf{71.35} & \textbf{76.50} & \textbf{68.21} & \textbf{74.45} \\
  \bottomrule
\end{tabular}
\caption{Results on ImageNet-R under the 10-task split with different self-supervised pre-training paradigms.}
\label{tab2}
\end{table}
\begin{table}[t]
\centering
\begin{tabular}{p{0.27\columnwidth} p{0.12\columnwidth} p{0.12\columnwidth} p{0.12\columnwidth} p{0.12\columnwidth}}
  \toprule
  \multirow{2}{*}{\textbf{Method}} &
  \multicolumn{2}{c}{\textbf{CUB-200}} &
  \multicolumn{2}{c}{\textbf{ImageNet-R}} \\
  \cmidrule(lr){2-3} \cmidrule(lr){4-5}
  & FAA($\uparrow$) & CAA($\uparrow$) & FAA($\uparrow$) & CAA($\uparrow$) \\
  \midrule
  Baseline &81.73  &83.93  &72.84  &74.78  \\
  ${w}$/ Rep. fusion &85.14  &87.49  &74.29  &78.32  \\
  ${w}$/ TR selection &86.58  &89.80  &76.13  &80.95  \\
  Ours & \textbf{87.43} & \textbf{90.71} & \textbf{77.21} & \textbf{81.84} \\
  \bottomrule
\end{tabular}
\caption{Ablation study of the proposed TRUST on CUB-200 and ImageNet-R (20-task splits).}
\label{tab:ablation}
\end{table}
\begin{figure*}[t]
\centering
\begin{minipage}{0.24\textwidth}
    \centering    \includegraphics[width=\linewidth]{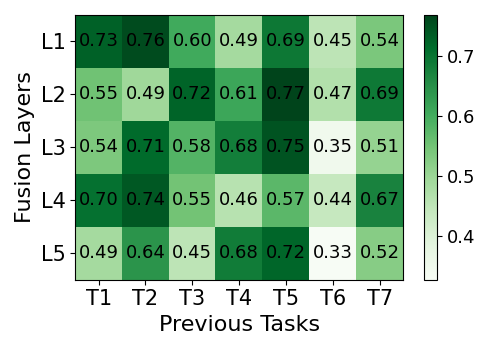}\\
    \small (a)
\end{minipage}
\hfill
\begin{minipage}{0.24\textwidth}
    \centering    \includegraphics[width=\linewidth]{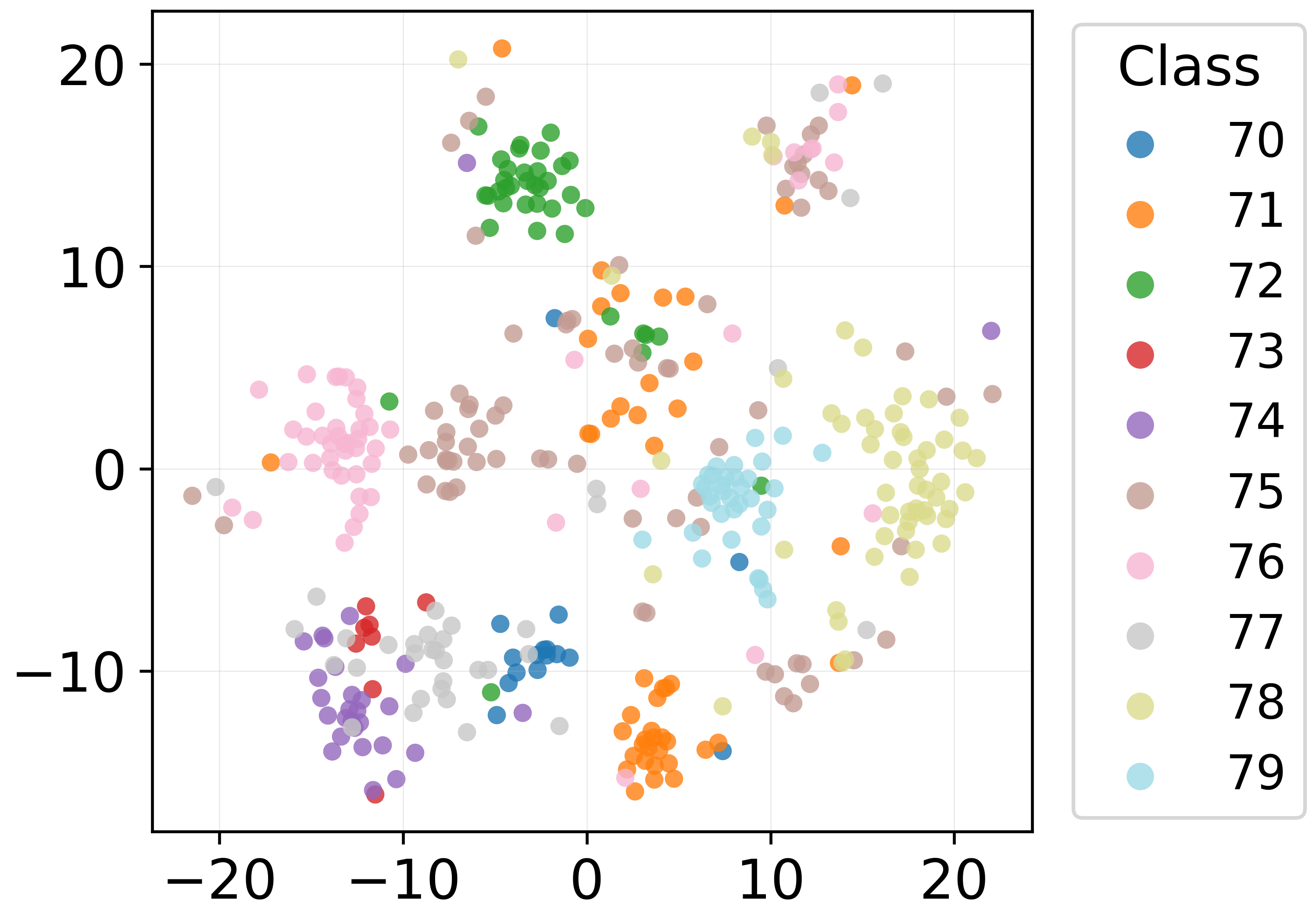}\\
    \small (b)
\end{minipage}
\hfill
\begin{minipage}{0.24\textwidth}
    \centering    \includegraphics[width=\linewidth]{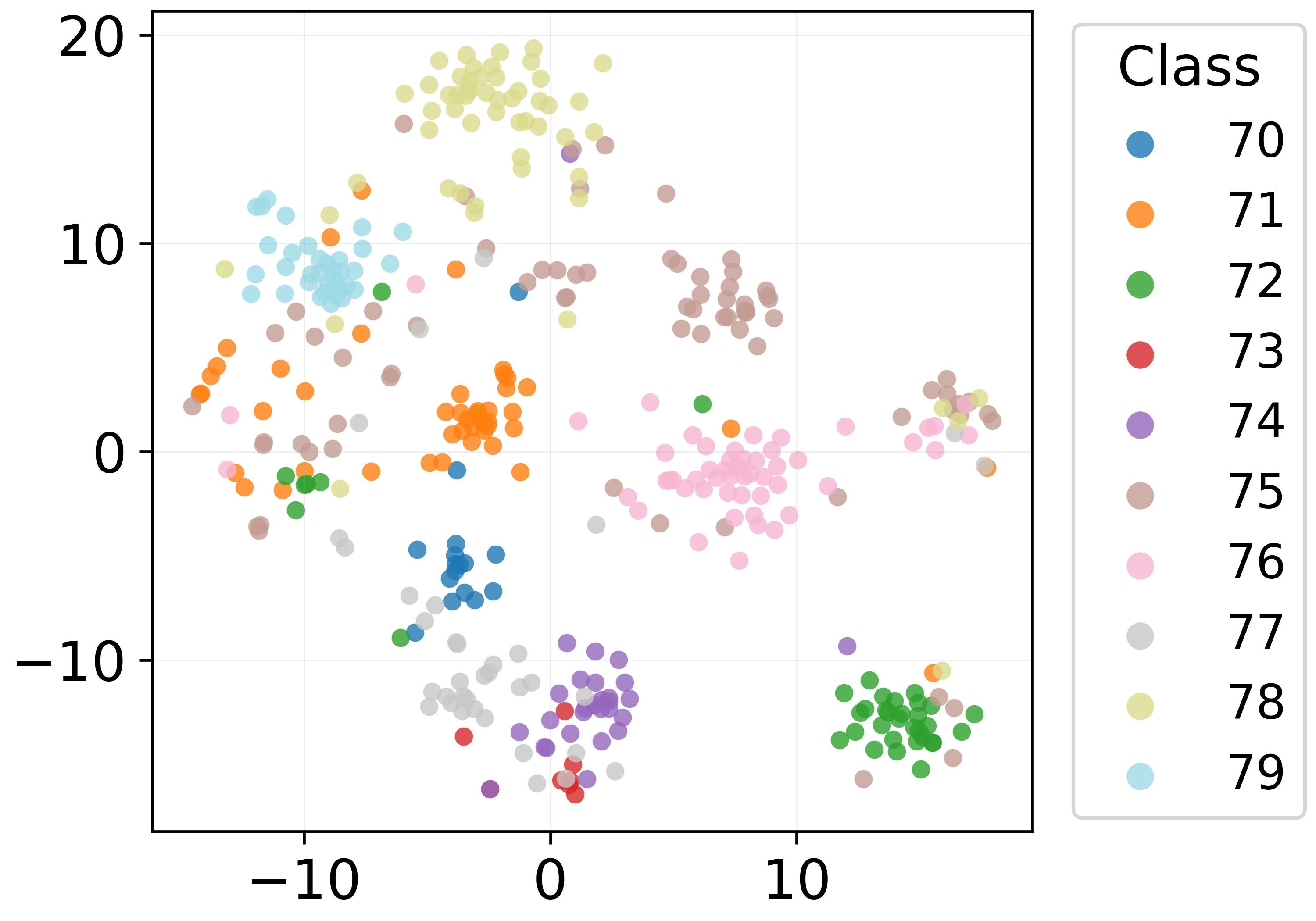}\\
    \small (c)
\end{minipage}
\hfill
\begin{minipage}{0.24\textwidth}
    \centering    \includegraphics[width=\linewidth]{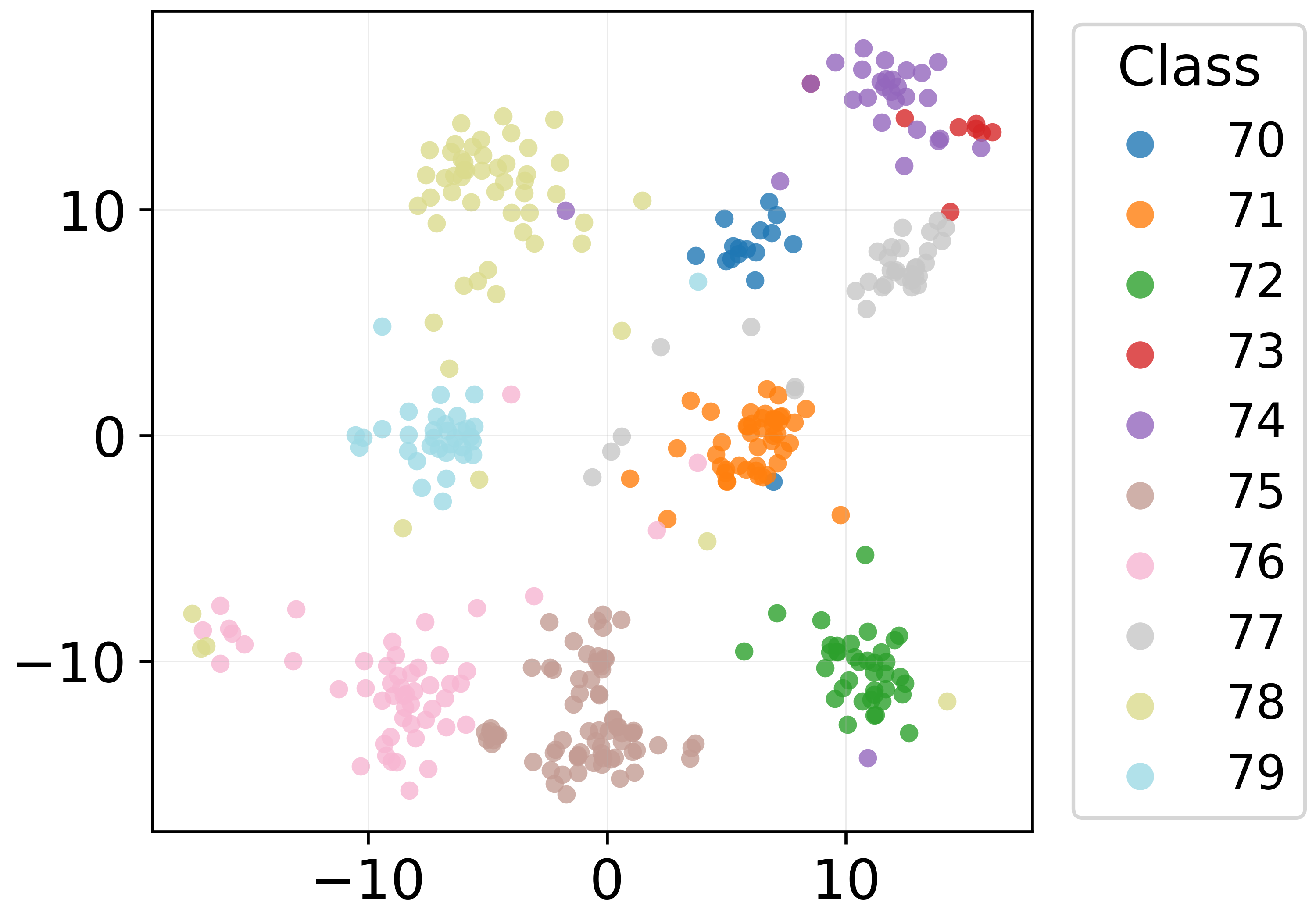}\\
    \small (d)
\end{minipage}
\caption{Visualization analysis of TRUST on ImageNet-R.
(a) Layer-wise transferability scores between the current task (T8) and previous tasks.
(b) t-SNE visualization without TRUST shows scattered and overlapping representations.
(c) Fusion with the low-transferability task (T6) provides limited improvement, suggesting that irrelevant historical knowledge is not beneficial.
(d) TRUST produces more compact and discriminative representations through representation-level selective transfer.
}
\label{fig:visualization}
\end{figure*}
\begin{figure}[t]
\centering
\begin{minipage}[t]{0.48\linewidth}
    \centering
    \includegraphics[width=\linewidth]{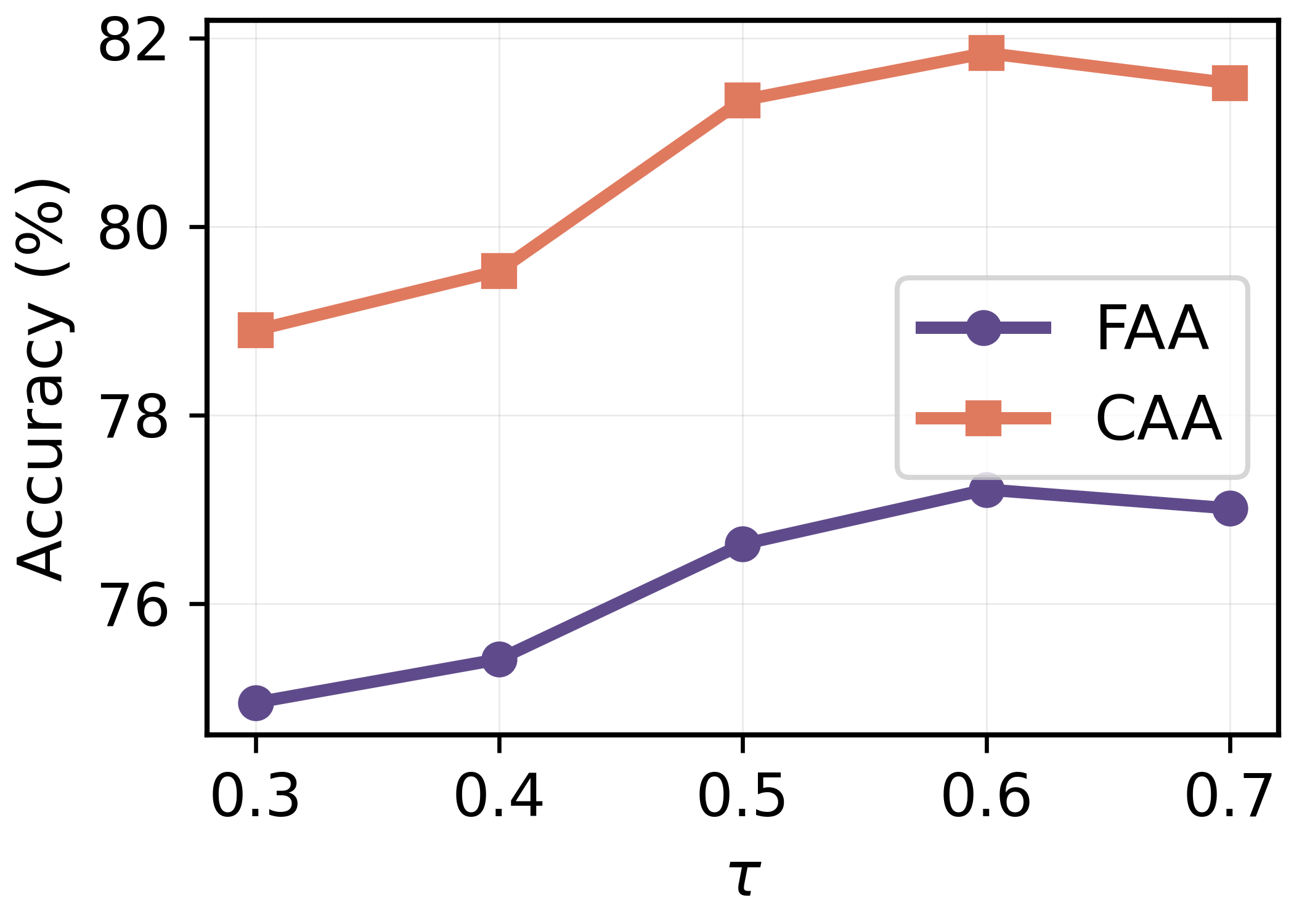}\\
\end{minipage}
\hfill
\begin{minipage}[t]{0.48\linewidth}
    \centering
    \includegraphics[width=\linewidth]{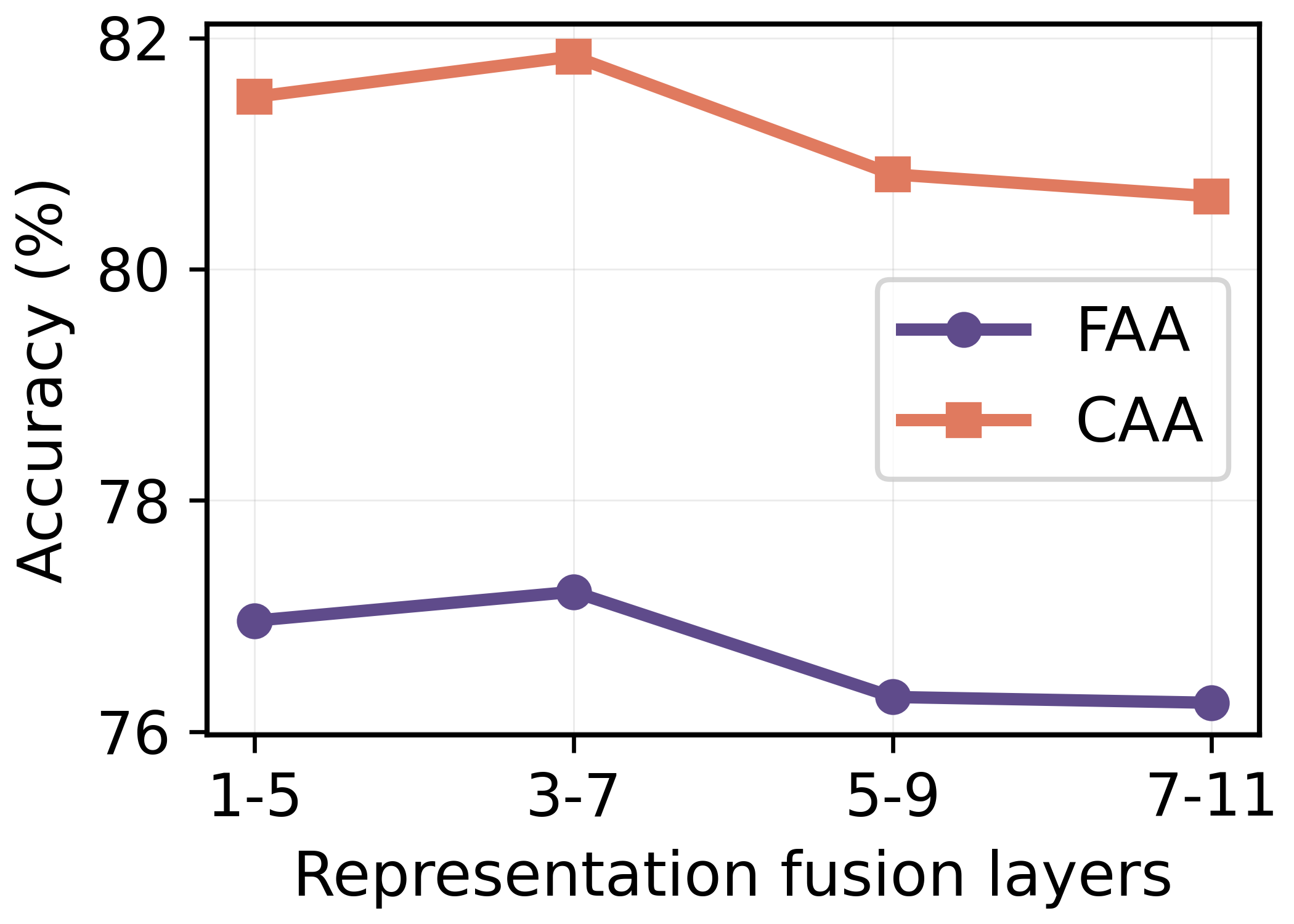}\\
\end{minipage}
\caption{Analysis of transferability tolerance $\tau$ and effect of representation fusion across different layers on ImageNet-R.}
\label{fig5}
\end{figure}
\paragraph{Comparison on Learning Process.}
Fig.~\ref{fig3} further illustrates the incremental learning dynamics of different methods. Across all datasets, TRUST maintains competitive accuracy throughout training and converges to higher final performance. Compared with existing methods, TRUST exhibits noticeably slower performance degradation as the number of tasks increases, especially on the challenging ImageNet-R benchmark with severe distribution shifts. The consistently stable curves suggest that trust-region-based source selection and representation-level fusion effectively balance plasticity and stability during continual learning, enabling reliable knowledge transfer over long task sequences.

\paragraph{Performance with Different Pre-training Paradigms.}
Following prior work~\citep{vq}, we further evaluate TRUST on ImageNet-R with different self-supervised pre-training paradigms, including DINO-1K~\citep{dino} and iBOT-1K~\citep{ibot}. As shown in Table~\ref{tab2}, TRUST consistently outperforms all prompt-based CL baselines under both pre-training settings. These gains demonstrate that TRUST is robust to the choice of pre-trained representations and can effectively exploit transferable historical knowledge across different pre-training paradigms. 

\subsection{Ablation Studies and Analysis}
\paragraph{Validation of TRUST.}
Table~\ref{tab:ablation} reports an ablation study that progressively enables the components of TRUST. The baseline learns only task-specific prompts and does not reuse historical knowledge, resulting in limited performance due to a lack of cross-task transfer. Introducing representation fusion (“w/ Rep. fusion”) improves performance by reusing representations induced by historical prompts, validating the benefit of transferring knowledge directly in the representation space. Further incorporating trust-region selection (“w/ TR selection”) brings consistent gains by filtering unreliable historical sources and turning unrestricted fusion into selective transfer. The full model (“Ours”) achieves the best results, suggesting that class-wise pseudo representations further stabilize the classifier in the class-incremental setting. 

Fig.~\ref{fig:visualization} visualizes the layer-wise trust-region selection and representation distributions on ImageNet-R. As shown in Fig.~\ref{fig:visualization}(a), the transferability scores between the current task $T_8$ and previous tasks vary across layers, confirming the necessity of layer-wise source selection. High-scoring tasks are selected as trust-region sources, while low-scoring tasks, such as $T_6$, are excluded. Fig.~\ref{fig:visualization}(b)-(c) further show that both no transfer and fusion with an unreliable low-transferability source produce suboptimal representations, either failing to exploit useful historical knowledge or introducing irrelevant sources. In contrast, TRUST forms more compact and separable clusters by selectively fusing reliable sources, as shown in Fig.~\ref{fig:visualization}(d). Additional visualizations in the appendix further support our motivation: prompt-space similarity is an unreliable proxy for task relatedness due to the nonlinear prompt-to-representation mapping, while TRUST yields clearer task- and class-level separation. These results demonstrate that TRUST enables effective and reliable representation-level transfer in prompt-based CL.
\paragraph{Sensitivity Analysis.} 
We analyze the sensitivity of the transferability tolerance $\tau$ and the representation fusion layers. Increasing $\tau$ from 0.3 to 0.6 consistently improves both FAA and CAA, indicating that filtering out low-transferability sources reduces negative transfer. A further increase to 0.7 slightly hurts performance, as useful transferable knowledge may also be excluded. Thus, we set $\tau=0.6$. For fusion layers, Layers 3-7 achieve the best results, suggesting that intermediate representations offer the best trade-off between task specificity and cross-task transferability. In contrast, shallow layers primarily encode low-level generic patterns, whereas deeper layers become overly task-specific. Additional analyses on the loss-balancing coefficients and the subspace energy threshold, together with computational cost analysis, are provided in the appendix.
\section{Conclusion}
In this paper, we proposed TRUST, a trust-region guided selective representation transfer framework for prompt-based CL. TRUST estimates task transferability from prompt-induced representation shifts, selects reliable historical tasks as layer-wise trust-region sources, and transfers their knowledge through representation-level fusion. By distilling the fused teacher representation into the current task prompt, TRUST enables positive transfer without directly modifying previous prompts. Extensive experiments across multiple benchmarks, pre-training paradigms, and long task sequences demonstrate the effectiveness of TRUST for reliable knowledge reuse in prompt-based CL.

\section*{Acknowledgments}
This research was partially supported by the Program of China Scholarship Council (Grant No.202406050033). We also gratefully acknowledge the Advanced Machine Learning and Data Analytics Research
(MARS) Lab at the University of Auckland.
\bibliography{main}

\clearpage

\twocolumn[
    \vbox{%
        \hsize\textwidth%
        \linewidth\hsize%
        \vskip 0.625in minus 0.125in%
        \centering%
        {\LARGE\bf
        Trust-Region Guided Selective Representation Transfer
        for Prompt-Based Continual Learning\par}%
        \vskip 0.2in plus 0.5fil minus 0.05in%
        {\Large\textbf{Appendix}\par}%
        \vskip .2em plus 0.25fil%
        \vskip 1.5em plus 2fil%
    }%
]

\section{A. Theoretical Analysis of Subspace-based Transferability}
\label{app:theory}

In this section, we provide additional analysis to justify the core design of TRUST: estimating task transferability through the geometric overlap of prompt-induced residual subspaces. The analysis shows that the proposed similarity score can be interpreted as a normalized projection overlap between task-specific representation shifts, and explains why high-overlap historical tasks are more suitable for representation-level knowledge transfer.

\paragraph{Prompt Residuals as Task-specific Representation Shifts.}

Let $f_{\theta}^{l}(\boldsymbol{x};\emptyset)$ denote the activation of the frozen backbone at layer $l$ without prompt injection, and let $f_{\theta}^{l}(\boldsymbol{x};\boldsymbol{p}_{t}^{l})$ denote the corresponding activation when the task-specific prompt $\boldsymbol{p}_{t}^{l}$ is inserted. We define the prompt residual representation as
\setcounter{equation}{0}
\renewcommand{\theequation}{A.\arabic{equation}}
\begin{equation}
    \boldsymbol{R}_{t}^{l}(\boldsymbol{x})
    =
    f_{\theta}^{l}(\boldsymbol{x};\boldsymbol{p}_{t}^{l})
    -
    f_{\theta}^{l}(\boldsymbol{x};\emptyset).
\end{equation}

Since the backbone parameters are frozen, the difference between the prompt-conditioned and prompt-free activations isolates the representation change induced by the prompt. Therefore, $\boldsymbol{R}_{t}^{l}(\boldsymbol{x})$ provides a direct descriptor of the task-specific effect of prompt $\boldsymbol{p}_{t}^{l}$ in the representation space.

For a set of samples from task $t$, the residual activation matrix
\begin{equation}
    \boldsymbol{A}_{t}^{l}
    =
    [
    \boldsymbol{R}_{t}^{l}(\boldsymbol{x}_{t}^{1}),
    \ldots,
    \boldsymbol{R}_{t}^{l}(\boldsymbol{x}_{t}^{n})
    ]
\end{equation}
collects the dominant directions along which prompt $\boldsymbol{p}_{t}^{l}$ perturbs the frozen representation. Applying SVD to $\boldsymbol{A}_{t}^{l}$ and retaining the leading singular vectors yields a compact subspace basis $\boldsymbol{B}_{t}^{l}$. This subspace captures the principal directions of prompt-induced representation shifts for task $t$ at layer $l$.

\paragraph{Projection Overlap between Prompt Residual Subspaces.}

Given two tasks $i$ and $t$, let $\boldsymbol{B}_{i}^{l}\in\mathbb{R}^{d_l\times r_i^l}$ and $\boldsymbol{B}_{t}^{l}\in\mathbb{R}^{d_l\times r_t^l}$ be orthonormal bases of their prompt residual subspaces at layer $l$. Their corresponding projection matrices are
\begin{equation}
    \boldsymbol{P}_{i}^{l}
    =
    \boldsymbol{B}_{i}^{l}(\boldsymbol{B}_{i}^{l})^{\top},
    \quad
    \boldsymbol{P}_{t}^{l}
    =
    \boldsymbol{B}_{t}^{l}(\boldsymbol{B}_{t}^{l})^{\top}.
\end{equation}

The squared projection-matrix distance between the two subspaces is
\begin{equation}
\begin{aligned}
    d_{P}^{2}(i,t)
    &=
    \left\|
    \boldsymbol{P}_{i}^{l}
    -
    \boldsymbol{P}_{t}^{l}
    \right\|_{F}^{2} \\
    &=
    \mathrm{tr}(\boldsymbol{P}_{i}^{l})
    +
    \mathrm{tr}(\boldsymbol{P}_{t}^{l})
    -
    2\mathrm{tr}(\boldsymbol{P}_{i}^{l}\boldsymbol{P}_{t}^{l}) \\
    &=
    r_i^l+r_t^l
    -
    2
    \left\|
    (\boldsymbol{B}_{i}^{l})^{\top}
    \boldsymbol{B}_{t}^{l}
    \right\|_{F}^{2}.
\end{aligned}
\end{equation}

Rearranging this expression gives the normalized projection overlap:
\begin{equation}
\begin{aligned}
    \mathrm{sim}_{l}(t,i)
    &=
    1-
    \frac{
    d_P^2(i,t)
    }{
    r_i^l+r_t^l
    } \\
    &=
    \frac{
    2
    \left\|
    (\boldsymbol{B}_{i}^{l})^{\top}
    \boldsymbol{B}_{t}^{l}
    \right\|_{F}^{2}
    }{
    r_i^l+r_t^l
    }.
\end{aligned}
\end{equation}

This is exactly the similarity score used in TRUST. Since
$\left\|(\boldsymbol{B}_{i}^{l})^{\top}\boldsymbol{B}_{t}^{l}\right\|_{F}^{2}$
equals the sum of squared cosines of the principal angles between the two subspaces, $\mathrm{sim}_{l}(t,i)$ measures their normalized geometric overlap. A larger value indicates that the two prompts induce representation shifts along more similar directions.
\begin{table*}[t]
\centering
\begin{tabular}{lcccccc}
\toprule
\multirow{2}{*}{\textbf{Method}} 
& \multicolumn{2}{c}{\textbf{5-task IN-R}} 
& \multicolumn{2}{c}{\textbf{10-task IN-R}} 
& \multicolumn{2}{c}{\textbf{20-task IN-R}} \\
\cmidrule(lr){2-3} 
\cmidrule(lr){4-5} 
\cmidrule(lr){6-7}
& {FAA} $\uparrow$ 
& {CAA} $\uparrow$ 
& {FAA} $\uparrow$ 
& {CAA} $\uparrow$ 
& {FAA} $\uparrow$ 
& {CAA} $\uparrow$ \\
\midrule
Joint-Train. 
& 80.36$\pm$0.87 & -- 
& 80.36$\pm$0.87 & -- 
& 80.36$\pm$0.87 & -- \\


FT++   
& 58.39$\pm$0.97 & 72.90$\pm$0.10 
& 50.23$\pm$0.19 & 67.72$\pm$1.20 
& 49.99$\pm$0.89 & 60.59$\pm$1.30 \\

L2P 
& 70.64$\pm$0.18 & 78.54$\pm$0.43 
& 69.26$\pm$0.09 & 77.69$\pm$0.88 
& 67.69$\pm$0.06 & 76.97$\pm$0.95 \\

DualPrompt  
& 73.89$\pm$0.24 & 79.08$\pm$0.82 
& 71.64$\pm$0.15 & 78.81$\pm$0.69 
& 69.59$\pm$0.01 & 77.07$\pm$1.31 \\

S-Prompt 
& 69.11$\pm$0.28 & 74.37$\pm$0.91 
& 66.62$\pm$0.30 & 69.50$\pm$1.00 
& 64.08$\pm$0.23 & 68.25$\pm$1.25 \\

CODA-Prompt 
& 75.21$\pm$0.21 & 78.91$\pm$0.64 
& 74.35$\pm$0.50 & 77.68$\pm$0.38 
& 73.35$\pm$0.14 & 75.48$\pm$1.45 \\

HiDe-Prompt 
& 75.00$\pm$0.05 & 79.68$\pm$0.43 
& 74.25$\pm$0.19 & 79.64$\pm$0.53 
& 73.71$\pm$0.37 & 79.14$\pm$0.72 \\

NoRGa
& 75.17$\pm$0.19 & 79.64$\pm$0.62 
& 74.39$\pm$0.08 & 79.68$\pm$0.41 
& 73.89$\pm$0.33 & 79.22$\pm$0.84 \\

OVOR 
& 75.81$\pm$0.16 & 79.31$\pm$0.42 
& 75.25$\pm$0.21 & 79.78$\pm$0.65 
& 72.45$\pm$0.42 & 77.60$\pm$1.15 \\

EvoPrompt
& 76.40$\pm$0.16 & 80.60$\pm$0.30 
& 75.60$\pm$0.08 & 79.77$\pm$0.10 
& 74.41$\pm$0.21 & 79.09$\pm$0.80 \\

VQ-Prompt 
& 76.09$\pm$0.10 & 79.29$\pm$0.50 
& 75.43$\pm$0.43 & 79.43$\pm$0.68 
& 74.83$\pm$0.24 & 78.91$\pm$0.62 \\

\textbf{Ours} 
& \textbf{78.13$\pm$0.32} & \textbf{82.96$\pm$0.49} 
& \textbf{77.55$\pm$0.48} & \textbf{82.27$\pm$0.45} 
& \textbf{77.21$\pm$0.22} & \textbf{81.84$\pm$0.26} \\
\bottomrule
\end{tabular}
\caption{Performance (\%) comparison on ImageNet-R with different numbers of tasks. 
FAA and CAA are averaged over 5 runs. 
$\uparrow$ indicates that higher is better. 
Bold denotes the best result among continual learning methods, excluding joint training.}
\label{tab1}
\end{table*}
\paragraph{Connection to Representation-level Transferability.} The above projection overlap provides a geometric interpretation of task transferability in the prompt-induced representation space. Suppose the prompt residual of the current task at layer $l$ can be decomposed with respect to the historical subspace $\mathcal{S}_{i}^{l}$:
\begin{equation}
    \boldsymbol{R}_{t}^{l}(\boldsymbol{x})
    =    \boldsymbol{P}_{i}^{l}\boldsymbol{R}_{t}^{l}(\boldsymbol{x})
    +
    (\boldsymbol{I}-\boldsymbol{P}_{i}^{l})\boldsymbol{R}_{t}^{l}(\boldsymbol{x}).
\end{equation}

The first term is the component aligned with the historical task subspace, while the second term is orthogonal to it. If $\mathcal{S}_{i}^{l}$ and $\mathcal{S}_{t}^{l}$ have high projection overlap, then a larger portion of the current task's prompt-induced shift lies in directions already captured by the historical task. In this case, the representation produced by prompt $\boldsymbol{p}_{i}^{l}$ is more likely to contain useful information for the current task.

Conversely, if the overlap is small, the historical prompt induces representation changes along directions that are largely orthogonal to the current task's dominant residual subspace. Fusing such representations may introduce task-irrelevant components and increase representation mismatch. This explains why unrestricted fusion from all historical prompts can cause negative transfer, and why TRUST restricts fusion to layer-wise trust-region sources.

\paragraph{Implication for Layer-wise Trust Regions.}

Different Transformer layers encode different levels of visual information. Lower layers often capture more local or low-level structures, while deeper layers are more related to high-level semantic concepts. As a result, two tasks may be compatible at one layer but less compatible at another. The layer-wise similarity $\mathrm{sim}_{l}(t,i)$ allows TRUST to estimate transferability at each fusion layer separately:
\begin{equation}
    \mathcal{T}_{t}^{l}
    =
    \{i<t \mid \mathrm{sim}_{l}(t,i)>\tau\}.
\end{equation}

Therefore, the trust region is not a fixed global set of tasks, but a layer-dependent set of reliable sources. This provides a more flexible mechanism for selective transfer, allowing TRUST to reuse historical knowledge only when the corresponding prompt-induced representation shifts are geometrically compatible with the current task.


\section{B. Experiments}
\subsection{Experimental Details}
\paragraph{Datasets.} We evaluate TRUST on three representative CL benchmarks: CIFAR-100, CUB-200, and ImageNet-R. CIFAR-100 contains 100 classes, which we randomly partition into 10 tasks. CUB-200 comprises fine-grained images of 200 bird species, randomly divided into 10 tasks with 20 classes each. ImageNet-R contains 200 ImageNet classes with diverse renditions and distribution shifts, making it a challenging benchmark for robustness and continual adaptation, and is split into 5, 10, or 20 disjoint tasks.
\paragraph{Baselines.} We compare TRUST against representative prompt-based methods, including L2P, DualPrompt, S-Prompt, CODA-Prompt, HiDe-Prompt, NoRGa, EvoPrompt, CPrompt, VQ-Prompt, OVOR, RainbowPrompt, and SMoPE. For most baselines, we follow the experimental protocols and hyperparameter settings reported in the original papers. For L2P, we adopt the variation from CODA-Prompt. In addition, we include “Joint Training” as the upper-bound performance. To establish a lower bound, we employ “FT++” as the sequential learning baseline.
\paragraph{Evaluation Metrics.}
 We adopt two widely used CL metrics, Final Average Accuracy (FAA) and
Cumulative Average Accuracy (CAA), as they inherently capture both plasticity and forgetting. FAA measures the overall average accuracy across all $T$ tasks after training. CAA measures the overall performance after learning each incremental task. Formally, let $A_{i,j}$ denote the average accuracy on the $i$-th task after learning the $j$-th task.
The FAA and CAA are calculated as:
\begin{equation}
    FAA=\frac{1}{T}\sum_{i=1}^{T}
A_{i,T},
\end{equation}
\begin{equation}
    CAA=\frac{1}{T}\sum_{j=1}^{T}\frac{1}{j}\sum_{i=1}^{j}
A_{i,j}.
\end{equation}

Larger FAA indicates greater learning capacity and less forgetting. FAA can be denoted as "Last-Acc", while CAA is denoted as "Inc-Acc".
\begin{figure*}[t]
\centering
\begin{minipage}{0.24\textwidth}
    \centering    \includegraphics[width=\linewidth]{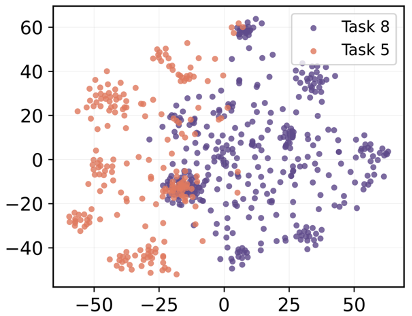}\\
    \small (a)
\end{minipage}
\begin{minipage}{0.24\textwidth}
    \centering    \includegraphics[width=\linewidth]{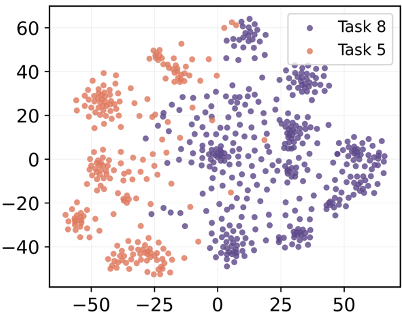}\\
    \small (b)
\end{minipage}
\begin{minipage}{0.24\textwidth}
    \centering    \includegraphics[width=\linewidth]{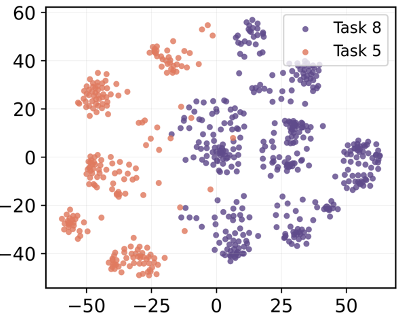}\\
    \small (c)
\end{minipage}
\caption{Task-level t-SNE visualization of representations for Task 5 and Task 8 on ImageNet-R. (a) Raw backbone representations without prompt tuning, showing substantial overlap between the two tasks. (b) Representations obtained with task-isolated prompt tuning, where considerable cross-task overlap remains. (c) Representations produced by the task-specific prompts learned with TRUST. Compared with the raw backbone representations and the task-isolated prompt tuning baseline, TRUST yields clearer task-level separation, reduces cross-task representation overlap, and produces more distinct class-level boundaries, while better preserving the local structure of the representation space.}
\label{fig6}
\end{figure*}
\begin{figure}[t]
\centering
\begin{minipage}[t]{0.49\linewidth}
    \centering
    \includegraphics[width=\linewidth]{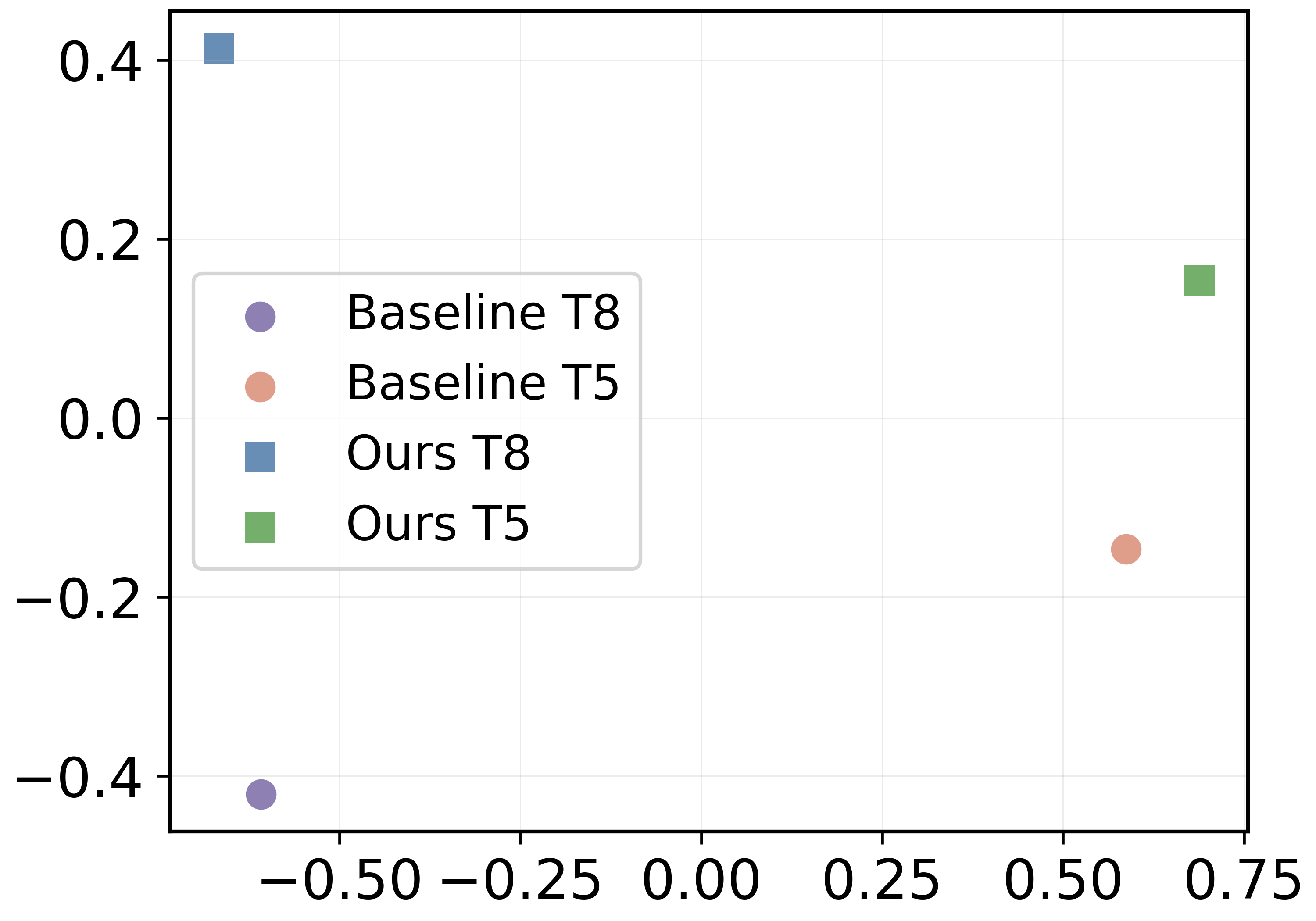}\\
    \small (a)
\end{minipage}
\hfill
\begin{minipage}[t]{0.49\linewidth}
    \centering
    \includegraphics[width=\linewidth]{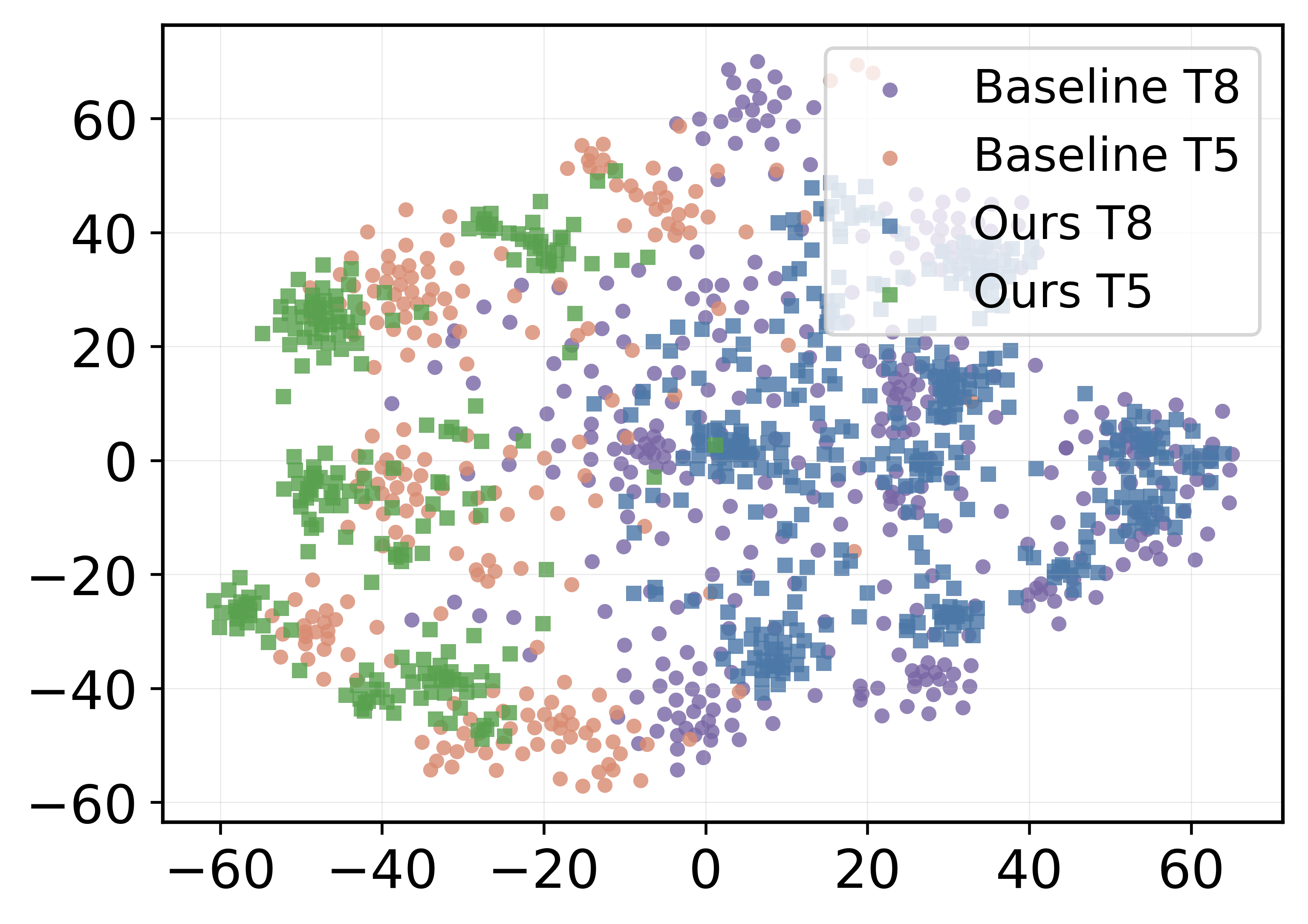}\\
    \small (b)
\end{minipage}
\caption{Task-level prompt centers and their induced representation distributions. (a) t-SNE visualization of the task-level prompt centers learned by the baseline and TRUST for Tasks 5 and 8. Each point is computed by averaging the task-specific prompts over all prompt layers, providing a task-level summary of the learned prompt configuration. (b) t-SNE visualization of the corresponding prompt-induced representations. The relative distances between task-level prompt centers do not directly correspond to the similarity of their induced representation, highlighting the nonlinear mapping from the prompt space to the representation space through the frozen backbone.}
\label{fig7}
\end{figure}
\paragraph{Implementation Details.}
We follow the training protocol of CODA-Prompt, including its optimizer, and use a learning rate of $0.03$ with a batch size of $64$. We train CIFAR-100 for 20 epochs and CUB-200 and ImageNet-R for 50 epochs. Each task uses a single base prompt of length $L_p=20$, and representation fusion is applied to five selected MSA layers (Layers 3-7). By default, we use an ImageNet-21K-pretrained ViT-B/16 backbone. We additionally evaluate self-supervised ViT-B/16 backbones pretrained with iBOT-1K and DINO-1K. For all experiments, we set the loss-balancing coefficients to $\lambda_{\mathrm{t}}=0.5$, $\lambda_{\mathrm{kd}}=0.3$, and $\lambda_{\mathrm{router}}=0.01$. For each task, we first warm up the current prompt for 5 epochs. We then construct its prompt-induced residual subspaces and perform trust-region selection using the transferability threshold $\tau=0.6$. The cumulative energy threshold for subspace construction is set to $\eta=0.90$. All experiments are implemented on an Nvidia Tesla A100 GPU 40GB.

\subsection{Additional Experimental Results}
\paragraph{Performance across Varying Task Lengths.}
Table~\ref{tab1} reports the performance on ImageNet-R under different task granularities, where the dataset is partitioned into 5, 10, and 20 tasks. This setting evaluates the scalability of different prompt-based CL methods as the task sequence becomes longer and task interference accumulates. Across all task lengths, TRUST consistently achieves the best FAA and CAA among all CL methods, demonstrating its robustness under varying task granularities. Under the 5-task setting, TRUST obtains 78.13\% FAA and 82.96\% CAA, outperforming the strongest baseline EvoPrompt by +1.73\% FAA and +2.36\% CAA. When the number of tasks increases to 10, TRUST achieves 77.55\% FAA and 82.27\% CAA. Compared with the best baseline, it improves FAA by +1.95\% over EvoPrompt and CAA by +2.49\% over OVOR. In the more challenging 20-task setting, TRUST still maintains strong performance with 77.21\% FAA and 81.84\% CAA, surpassing the strongest baselines by +2.38\% FAA over VQ-Prompt and +2.62\% CAA over NoRGa.

These results show that TRUST scales well as the task sequence becomes longer. From 5 to 20 tasks, TRUST only drops by 0.92\% in FAA and 1.12\% in CAA, indicating a slower performance degradation under increasingly fine-grained task splits. This stability suggests that the proposed framework effectively filters unreliable historical sources and reduces accumulated negative transfer. Meanwhile, representation-level fusion enables the model to exploit useful historical knowledge across tasks, rather than treating each task independently or reusing previous prompts without verification. Overall, the results demonstrate that TRUST provides reliable knowledge reuse across different task lengths in class-incremental learning.
\paragraph{Visualization Analysis on TRUST.}
We further provide qualitative visualizations to analyze the effectiveness of TRUST. Fig.~\ref{fig6}(a) shows that the raw backbone representations of Task 5 and Task 8 are highly entangled, indicating that the frozen backbone alone cannot sufficiently separate task-specific structures. 
After applying task-specific prompt tuning, Fig.~\ref{fig6}(b) shows improved task-level separation, suggesting that task prompts can adapt the frozen backbone representations to some extent. However, considerable cross-task overlap still remains, and several local clusters from different tasks are mixed together, implying that task isolation alone cannot fully exploit transferable knowledge or resolve representation interference. In contrast, TRUST further alleviates task-level overlap and produces more compact and separable representations, as shown in Fig.~\ref{fig6}(c). The clearer separation between tasks and sharper class-level boundaries demonstrate that selective transfer from trusted historical sources helps the current task absorb useful knowledge while suppressing interference from unrelated tasks.

Fig.~\ref{fig7} further supports our motivation that prompt-space similarity is an unreliable proxy for task relatedness. Although the task-level prompt centers learned by the baseline and TRUST appear close or only weakly separated in the prompt space, their induced representations exhibit substantially different distributions after passing through the frozen backbone. 
This discrepancy indicates that the mapping from prompts to representations is highly nonlinear and layer-dependent, so distances in the prompt space do not necessarily reflect representation-level task relatedness. Therefore, directly reusing or aggregating prompts may introduce misleading knowledge transfer signals. These observations justify the core design of TRUST: instead of estimating transferability from prompt parameters, TRUST measures representation-space compatibility through prompt-induced residual subspaces and performs fusion only over selected trust-region sources. Overall, the visualizations confirm that TRUST provides a more reliable and effective mechanism for representation-level knowledge reuse in prompt-based CL.
\begin{figure}[t]
\centering
\begin{minipage}{0.23\textwidth}
    \centering    \includegraphics[width=\linewidth]{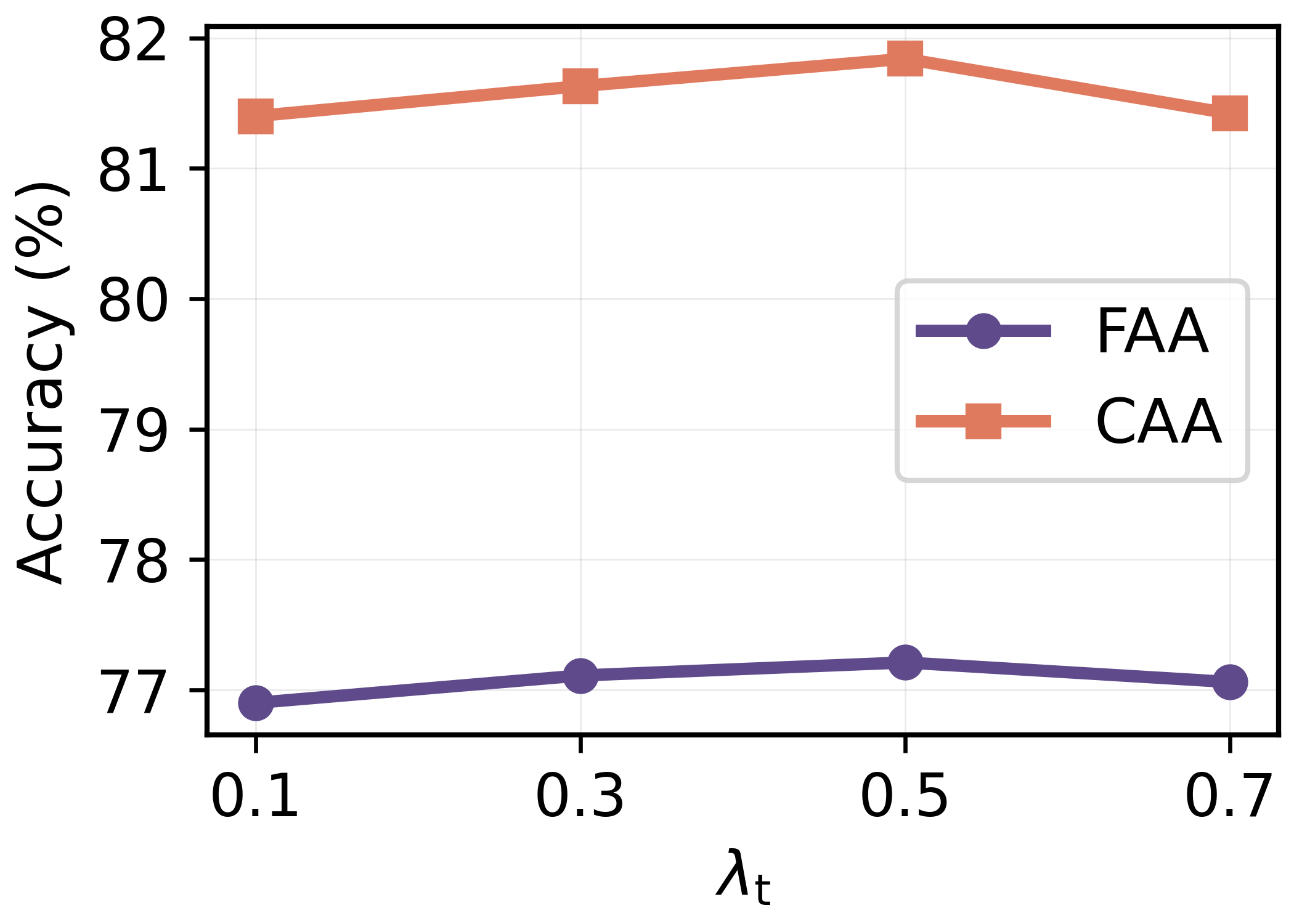}\\
    \small (a)
\end{minipage}
\begin{minipage}{0.23\textwidth}
    \centering    \includegraphics[width=\linewidth]{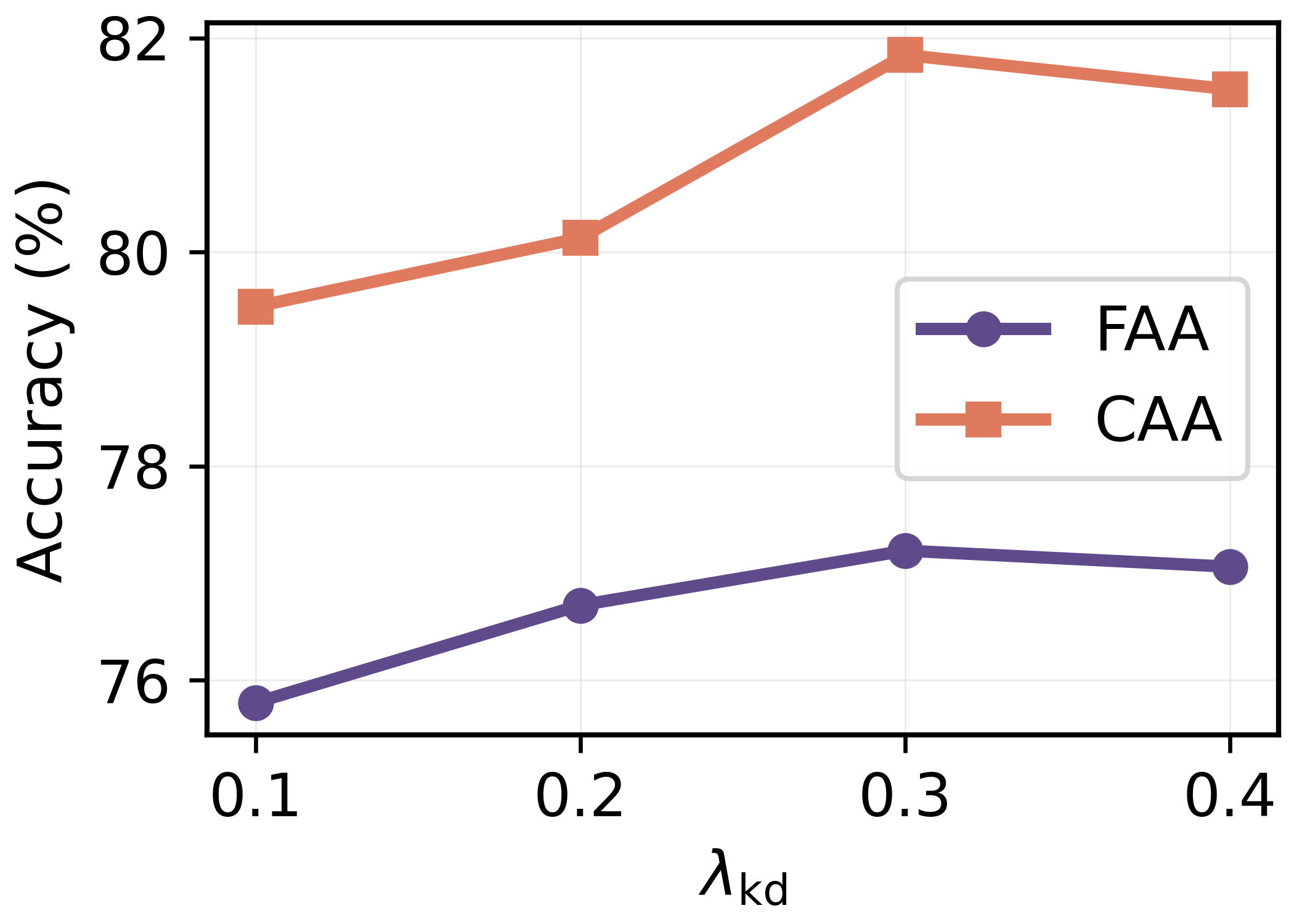}\\
    \small (b)
\end{minipage}
\begin{minipage}{0.23\textwidth}
    \centering    \includegraphics[width=\linewidth]{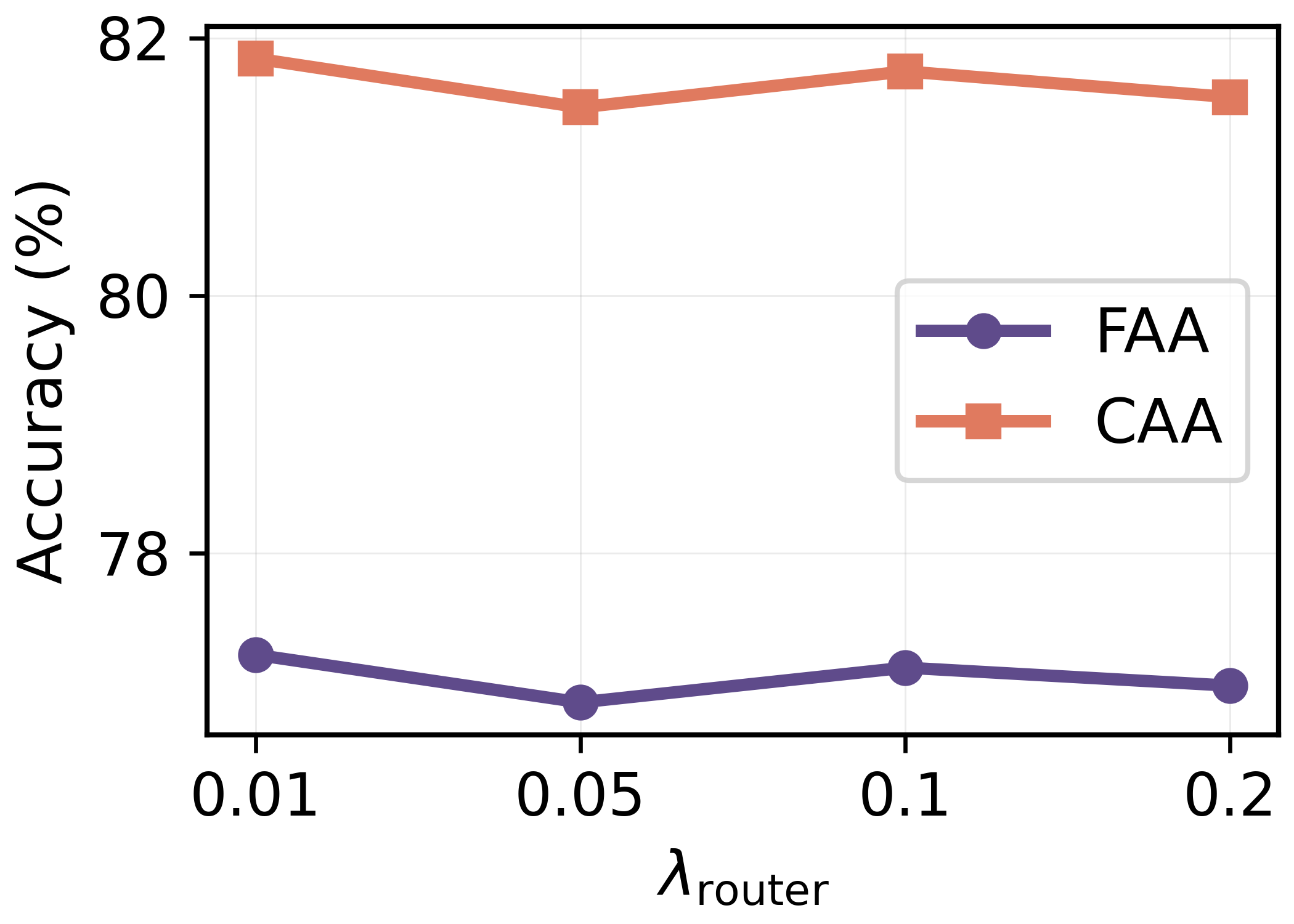}\\
    \small (c)
\end{minipage}
\begin{minipage}{0.23\textwidth}
    \centering    \includegraphics[width=\linewidth]{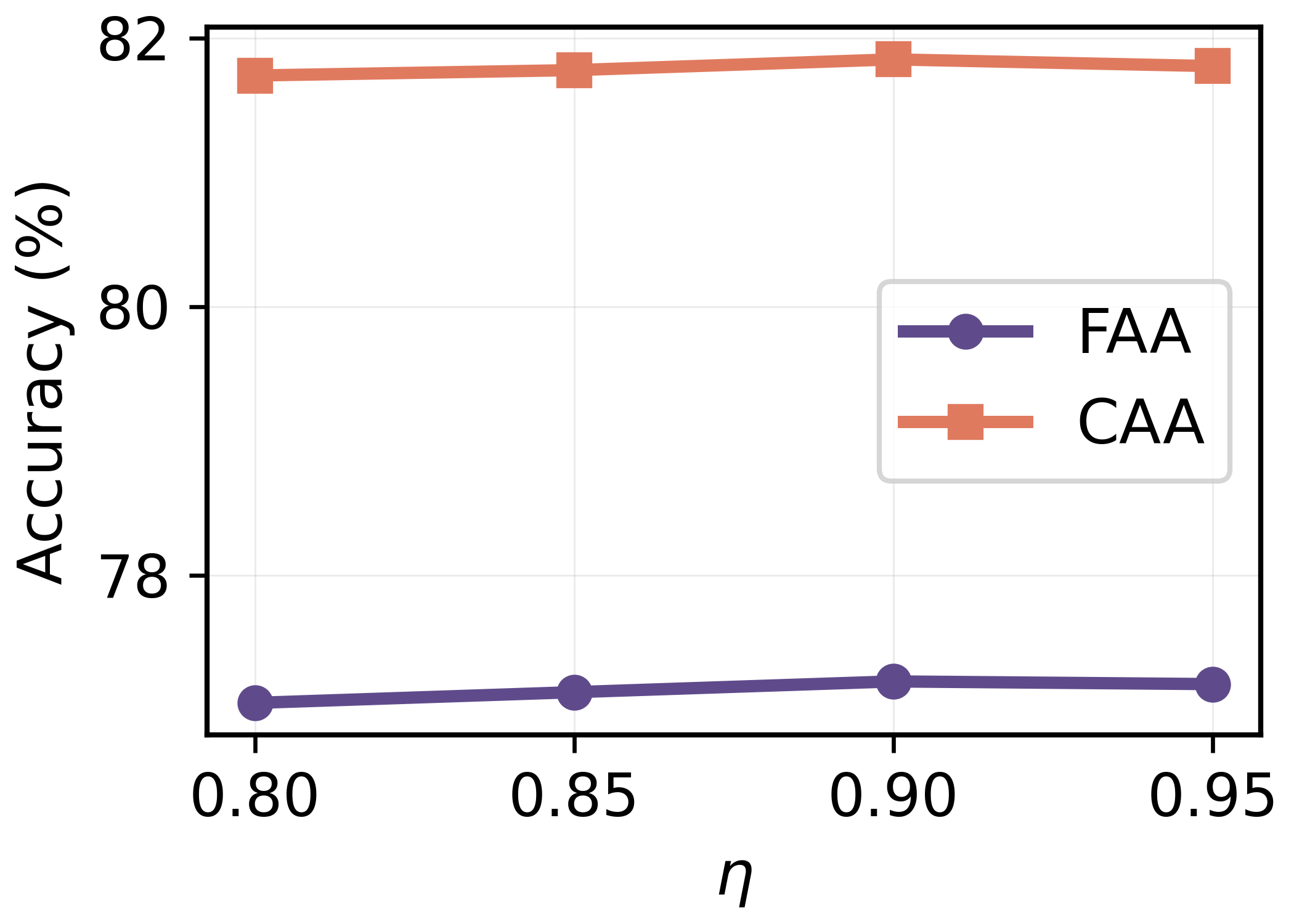}\\
    \small (d)
\end{minipage}
\caption{
Sensitivity analysis of TRUST on ImageNet-R. 
We vary one hyperparameter at a time while keeping the others fixed. 
(a) Effect of the teacher classification loss weight $\lambda_{\mathrm{t}}$. 
(b) Effect of the representation distillation loss weight $\lambda_{\mathrm{kd}}$. 
(c) Effect of the router regularization weight $\lambda_{\mathrm{router}}$. 
(d) Effect of the energy threshold $\eta$ for constructing prompt residual subspaces. 
}
\label{fig8}
\end{figure}
\paragraph{Sensitivity Analysis.} We conduct a one-factor-at-a-time sensitivity analysis to study the influence of the main hyperparameters in TRUST. 
Specifically, we vary the loss balancing coefficients 
$\lambda_{\mathrm{t}}\in\{0.1,\allowbreak 0.3,\allowbreak 0.5,\allowbreak 0.7\allowbreak\}$, 
$\lambda_{\mathrm{kd}}\in\{0.1,\allowbreak 0.2,\allowbreak 0.3,\allowbreak 0.4\allowbreak\}$, and 
$\lambda_{\mathrm{router}}\in\{0.01,\allowbreak 0.05,\allowbreak 0.1,\allowbreak 0.2\allowbreak\}$, 
as well as the energy threshold 
$\eta\in\{0.80,\allowbreak 0.85,\allowbreak 0.90,\allowbreak 0.95\allowbreak\}$ 
for constructing prompt residual subspaces, while keeping the other hyperparameters fixed. As shown in Fig.~\ref{fig8}(a), TRUST is relatively stable with respect to $\lambda_{\mathrm{t}}$. 
Both FAA and CAA remain within a narrow range, and the best performance is obtained around $\lambda_{\mathrm{t}}=0.5$. 
This indicates that the supervised teacher loss helps maintain the discriminability of the fused teacher representation, but an overly large weight may slightly weaken the balance between teacher supervision and student learning. Fig.~\ref{fig8}(b) shows that the representation distillation weight $\lambda_{\mathrm{kd}}$ has a more visible influence. 
Performance improves as $\lambda_{\mathrm{kd}}$ increases from $0.1$ to $0.3$, suggesting that stronger alignment between the student representation and the trust-region-fused teacher representation facilitates knowledge transfer. 
However, further increasing $\lambda_{\mathrm{kd}}$ to $0.4$ leads to a slight drop, indicating that excessive distillation may over-constrain the current learning. 
Thus, a moderate distillation provides the best trade-off between absorbing historical knowledge and preserving current-task adaptability. 

Fig.~\ref{fig8}(c) reports the effect of the router regularization weight $\lambda_{\mathrm{router}}$. 
The results show that TRUST is not highly sensitive to this parameter, with both FAA and CAA changing only mildly across different values. This suggests that the router regularizer mainly serves as a stabilizing term for prompt-key matching, while the major performance gains come from trust-region source selection and representation-level fusion. Finally, Fig.~\ref{fig8}(d) studies the effect of the energy threshold $\eta$ used to construct prompt residual subspaces. 
The performance remains stable across different values of $\eta$, demonstrating that TRUST is robust to the retained subspace dimensionality. A moderate threshold around $\eta=0.90$ yields slightly better results, indicating that retaining sufficient dominant residual directions is beneficial for estimating representation-space compatibility. 
Overall, the sensitivity analysis shows that TRUST performs consistently across a reasonable range of hyperparameters, confirming the robustness of the proposed optimization objective and subspace-based trust-region selection mechanism.
\begin{table}[t]
\centering
\begin{tabular}{lccc}
\toprule
\textbf{Method} & \textbf{Train(s)} & \textbf{Infer.(s)} & \textbf{Params(M)}\\
\midrule
L2P &14.17 &2.26 &4.78 \\
DualPrompt &14.09 &2.38 &2.18 \\
CODA-Prompt &14.14 &3.69 &7.98 \\
HiDe-Prompt & 26.92 & 4.78 & 8.42 \\
NoRGa & 27.22 &4.93 &8.42 \\
VQ-Prompt & 11.18 & 2.54 & 0.50 \\
RainbowPrompt & 19.71 & 3.94 & 9.98 \\
Ours &21.20 &2.56 &6.45 \\
\bottomrule
\end{tabular}
\caption{
Computational efficiency on ImageNet-R under the 20-task split.
Training and inference time are reported in seconds per epoch.
}
\label{tab:efficiency}
\end{table}
\paragraph{Computational Efficiency Analysis.}
Table~\ref{tab:efficiency} reports the computational efficiency on ImageNet-R under the 20-task split. 
TRUST requires 21.20 seconds per training epoch, which is higher than lightweight prompt-pool methods such as L2P, CODA-Prompt, and VQ-Prompt, due to the additional trust-region selection and representation fusion modules. 
However, its training cost remains lower than HiDe-Prompt and NoRGa, and is comparable to RainbowPrompt. 
In terms of inference, TRUST takes only 2.56 seconds per epoch, which is close to L2P and VQ-Prompt and much faster than CODA-Prompt, HiDe-Prompt, NoRGa, and RainbowPrompt. 
Moreover, TRUST uses 6.45M trainable parameters, fewer than CODA-Prompt, HiDe-Prompt, NoRGa, and RainbowPrompt. 
These results show that TRUST achieves a practical efficiency-performance trade-off: the proposed trust-region guided fusion introduces moderate training overhead, but maintains competitive inference efficiency and parameter complexity while delivering superior CL performance.

\paragraph{Final Forgetting Measure.}
To further evaluate the ability of different methods to mitigate forgetting and negative transfer, we report the final forgetting measure (FFM) on the 20-task ImageNet-R split. 
Let $A_{i,j}$ denote the accuracy on task $j$ after learning task $i$. 
After all $T$ tasks are learned, FFM is defined as
\begin{equation}
    \mathrm{FFM}
    =
    \frac{1}{T-1}
    \sum_{i=1}^{T-1}
    \max_{t\in\{i,\ldots,T-1\}} \left(A_{i,t}
    -
    A_{i,T}
    \right).
\end{equation}

This metric quantifies the performance drop of previous tasks after learning the full task sequence, and can be regarded as a proxy for evaluating harmful interference during continual learning. A lower FFM suggests that the method is less affected by interference from newly learned tasks and better preserves previously learned knowledge.

As shown in Table~\ref{tab3}, TRUST achieves the lowest FFM of $3.87\%$ among the compared methods, reducing forgetting by $1.34\%$ compared with VQ-Prompt and by $1.51\%$ compared with NoRGa. 
Meanwhile, TRUST also obtains the highest FAA of $77.21\%$, outperforming all baselines in final average accuracy. 
These results indicate that the proposed trust-region selection and representation-level fusion not only improve final performance, but also help reduce harmful interference by filtering unreliable historical sources and transferring knowledge only from representation-compatible tasks. 
This further supports the necessity of selective representation-level transfer for reliable historical knowledge reuse in prompt-based CL.

\begin{table}[t]
\centering
\begin{tabular}{lccc}
  \toprule
  \multirow{2}{*}{\textbf{Method}} &
  \multicolumn{2}{c}{\textbf{20-task IN-R}} \\
  \cmidrule(lr){2-3} 
  & FAA($\uparrow$) & FFM($\downarrow$) \\
  \midrule
  L2P &67.69$\pm$0.06 & 6.86$\pm$0.38 \\
  DualPrompt & 69.59$\pm$0.01 &
  6.51$\pm$0.32 \\
  CODA-Prompt & 73.35$\pm$0.14 & 6.62$\pm$0.39 \\
  HiDe-Prompt & 73.71$\pm$0.37 & 5.72$\pm$0.45 \\
  NoRGA & 73.89$\pm$0.33 & 5.38$\pm$0.41 \\
  VQ-Prompt & 74.83$\pm$0.24 & 5.21$\pm$0.36 \\
  RainbowPrompt &76.08$\pm$0.37 & 4.68$\pm$0.56 \\
  Ours &\textbf{77.21$\pm$0.22}&\textbf{3.87$\pm$0.28}\\
  \bottomrule
\end{tabular}
\caption{Final average accuracy (FAA) and final forgetting (FFM) on the 20-task ImageNet-R split.}
\label{tab3}
\end{table}

\section{C. Pseudocode}
To clarify the overall training procedure, we provide the pseudocode of the two main components of TRUST. 
Algorithm~\ref{alg:trust_selection} details the construction of the current-task residual subspaces and the selection of layer-wise trust regions, while Algorithm~\ref{alg:trust_fusion} describes how representations from compatible historical tasks are selectively transferred to optimize the current prompt.
\begin{algorithm}[ht]
\caption{Transferability-aware Trust Region Selection}
\label{alg:trust_selection}
\begin{algorithmic}[1]
\REQUIRE Current task dataset $\mathcal{D}_t$; current prompt $\boldsymbol{P}_t$; frozen backbone $f_\theta$; prompted layers $\mathcal{S}$; stored historical subspaces $\{\boldsymbol{B}_i^l\}_{i<t,l\in\mathcal{S}}$; energy threshold $\eta$; transferability tolerance $\tau$; number of warm-up epochs $E_w$
\ENSURE Layer-wise trust regions $\{\mathcal{T}_t^l\}_{l\in\mathcal{S}}$
\FOR{$epoch=1,\ldots,E_w$}
\FOR{$(\boldsymbol{x}_j^t,y_j^t)\in D_t$}
        \STATE Compute prompt-conditioned representation
        \STATE Optimize current prompt $\boldsymbol{P}_t$
\ENDFOR
\ENDFOR
\FOR{each prompted layer $l\in\mathcal{S}$}
    \FOR{$(\boldsymbol{x}_j^t,y_j^t)\in D_t$}
        \STATE Compute prompt residual as Eq.(1)
    \ENDFOR
    
    \STATE Construct residual activation matrix as Eq.(2) 
    \STATE Construct current residual subspace basis
    \STATE Initialize trust region $\mathcal{T}_t^l\leftarrow\emptyset$    
    \FOR{each historical task $i<t$}
        \STATE Measure transferability by Eq.(7) \IF{$\mathrm{sim}_l(t,i)>\tau$}
            \STATE Add task $i$ into trust region as Eq.(8)
        \ENDIF
    \ENDFOR
\ENDFOR
\STATE Select and keep $\mathcal{T}_t^l$ fixed for subsequent training
\RETURN $\{\mathcal{T}_t^l\}_{l\in\mathcal{S}}$
\end{algorithmic}
\end{algorithm}

\begin{algorithm}[ht]
\caption{Trust-Region Guided Representation Fusion}
\label{alg:trust_fusion}
\begin{algorithmic}[1]
\REQUIRE Current task dataset $\mathcal{D}_t$; current prompt $\boldsymbol{P}_t$; historical prompts $\{\boldsymbol{P}_i\}_{i<t}$; frozen backbone $f_\theta$; fusion layers $\mathcal{S}$; layer-wise trust regions $\{\mathcal{TR}_t^l\}_{l\in\mathcal{S}}$; loss weights $\lambda_{\mathrm{t}}$, $\lambda_{\mathrm{kd}}$, $\lambda_{\mathrm{router}}$; number of epochs $E$
\ENSURE Current prompt $\boldsymbol{P}_t$ and subspaces $\{\boldsymbol{B}_t^l\}_{l\in\mathcal{S}}$

\FOR{$epoch=E_w,\ldots,E$}
    \FOR{$(\boldsymbol{x}_j^t,y_j^t)\in \mathcal{D}_t$}
        \STATE Obtain student representation $\boldsymbol{h}_{s}$ and logits $\boldsymbol{z}_{s}$
        \FOR{each fusion layer $l\in\mathcal{S}$}
            \STATE Set current CLS token as query $\boldsymbol{q}_{t}^{l}$
            \STATE Construct candidate source set $\mathcal{C}_{t}^{l}=\{t\}\cup\mathcal{TR}_{t}^{l}$

            \FOR{each source task $i\in\mathcal{C}_{t}^{l}$}
                \STATE Obtain source representations $\boldsymbol{Z}_{i}^{l}$
                \STATE Retrieve source representation as Eq.(11)
               
                \STATE Adapt retrieved representation as Eq.(12)
                
            \ENDFOR

            \STATE Fuse adapted representations as Eq.(13)
            \STATE Propagate to the next layer as Eq.(14)
        \ENDFOR

        \STATE Obtain teacher representation $\boldsymbol{h}_{t}$ and logits $\boldsymbol{z}_{t}$
        \STATE Compute total loss as Eq.(16)
        \STATE Update current prompt $\boldsymbol{P}_t$
    \ENDFOR
\ENDFOR
\STATE Construct current residual subspaces $\{\boldsymbol{B}_t^l\}_{l\in\mathcal{S}}$
\RETURN $\boldsymbol{P}_t$ and $\{\boldsymbol{B}_t^l\}_{l\in\mathcal{S}}$
\end{algorithmic}
\end{algorithm}
\newpage 


\end{document}